\documentclass{article}

\usepackage{microtype}
\usepackage{graphicx}
\usepackage{subcaption}
\usepackage{booktabs} 
\usepackage{makecell}
\usepackage{multirow}
\usepackage{bm}
\usepackage{hyperref}

\usepackage[preprint]{icml2027}

\usepackage{amsmath}
\usepackage{amssymb}
\usepackage{mathtools}
\usepackage{amsthm}

\usepackage[capitalize,noabbrev]{cleveref}

\usepackage{booktabs}  
\usepackage{amssymb}   
\usepackage{pifont}    
\usepackage{xcolor}    

\definecolor{checkgreen}{rgb}{0.13, 0.6, 0.13}
\definecolor{crossred}{rgb}{0.8, 0.1, 0.1}

\theoremstyle{plain}
\newtheorem{theorem}{Theorem}[section]
\newtheorem{proposition}[theorem]{Proposition}

\theoremstyle{definition}

\theoremstyle{remark}



\usepackage{algorithm}
\usepackage{algpseudocode}
\algrenewcommand\alglinenumber[1]{\scriptsize #1:}

\usepackage[textsize=tiny]{todonotes}

\icmltitlerunning{Incorporating lineage knowledge into single-cell dynamics modeling via coupled optimal transport}

\begin{document}

\twocolumn[
  \icmltitle{Toward knowledge-informed dynamics inference: Incorporating lineage knowledge into single-cell dynamics modeling via coupled optimal transport}



  \icmlsetsymbol{equal}{*}

  \begin{icmlauthorlist}
    \icmlauthor{Junda Ying}{bicmr,equal}
    \icmlauthor{Zhiwei Zeng}{cqb,equal}
    \icmlauthor{Siyi Song}{sms,equal}
    \icmlauthor{Muxin Hu}{sms,equal}
    \icmlauthor{Peijie Zhou}{cqb,cmlr,bigdata,ai4s}
    \icmlauthor{Lei Zhang}{bicmr,cqb,sms,cmlr,ai}
  \end{icmlauthorlist}

  \icmlaffiliation{bicmr}{Beijing International Center for Mathematical Research, Peking University}
  \icmlaffiliation{sms}{School of Mathematical Sciences, Peking University}
  \icmlaffiliation{cqb}{Center for Quantitative Biology, Peking University}
  \icmlaffiliation{cmlr}{Center for Machine Learning Research, Peking University}
  \icmlaffiliation{bigdata}{National Engineering Laboratory for Big Data Analysis and Applications, Beijing}
  \icmlaffiliation{ai4s}{AI for Science Institute, Beijing}
  \icmlaffiliation{ai}{Institute for Artificial Intelligence, Peking University, Beijing}

  \icmlcorrespondingauthor{Peijie Zhou}{pjzhou@pku.edu.cn}
  \icmlcorrespondingauthor{Lei Zhang}{zhangl@math.pku.edu.cn}

  \icmlkeywords{Machine Learning, ICML}

  \vskip 0.3in
]



\printAffiliationsAndNotice{\icmlEqualContribution}  

\begin{abstract}
Dynamic optimal transport (OT) provides a principled framework for reconstructing continuous time cellular dynamics from snapshots observed at discrete time points. However, most existing dynamic OT methods are designed for fully unpaired data and do not readily incorporate prior correspondences knowledge provided by lineage barcodes. Conversely, OT-based methods that exploit such knowledge are largely static, leaving principled continuous time reconstruction underexplored. To bridge this gap, we introduce Coupled OT Flow Matching (COT-FM), a framework that encodes partial correspondence knowledge through a shared deformation field to guide both transport couplings and continuous time dynamics. Theoretically, we develop a dynamic formulation of COT and establish its static-dynamic equivalence. Algorithmically, we derive an efficient, simulation-free flow matching method for learning dynamic COT flows. Experiments demonstrate that COT-FM effectively incorporates lineage knowledge into dynamics inference and generalizes to unseen clonal lineages.
\end{abstract}

\section{Introduction}
\label{sec:introduction}
Understanding how cells change their states and commit to distinct fates is a fundamental problem in developmental biology, with broad implications for tissue regeneration, disease progression, and cellular reprogramming. Although advances in single-cell sequencing enable high-resolution characterization of cellular states, the destructive nature of most single-cell measurements makes direct tracking of individual cells over time impossible. This leads to the trajectory inference problem: reconstructing continuous cellular dynamics from discretely observed population snapshots.

Optimal transport (OT) has emerged as a powerful mathematical framework for trajectory inference. Early approaches, such as Waddington-OT \cite{waddingot}, estimate cellular correspondences between consecutive time points through static OT \citep{kantorovich1942translocation}. Subsequent methods employ NeuralODE \citep{NeuralODE} or NeuralSDE to reconstruct continuous time dynamics consistent with observed distributions \cite{trajectorynet,mioflow,PRESCIENT,scnode}. These methods simulate trajectories and back propagate through it during training. More recently, flow matching \citep{cfm_lipman} and its connections to dynamical OT \citep{benamou2000computational} have enabled more efficient simulation-free learning methods of population dynamics \citep{cfm_tong}, including those involving stochasticity and population growth \cite{tong2023simulationfree,wfr_fm}.

However, most existing dynamic OT frameworks are designed for totally unpaired population snapshots, inferring dynamics only from observed distributions. Alignment of population distributions does not necessarily imply recovery of individual cell fate. Different transport plans may share identical marginals while encoding distinct cell fate decisions \cite{weinreb2020lineage,lu2026lotus}. Lineage tracing technologies offer an opportunity to tackle with this difficulty by providing many-to-many correspondences between cells across time points via barcodes. We denote this setting as partially paired. Several static methods have exploited such information. They incorporated lineage knowledge into the estimation of static cellular transition maps \cite{forrow2021lineageot,wang2022cospar,moslin2024}. Recent approaches also tried to integrate lineage-aware transport penalties, or clone-level transport loss into continuous dynamical models \cite{sun2026tracingflow,lu2026lotus}.

These developments motivate a general question: \textbf{how can prior correspondence information be systematically incorporated into the OT framework to guide continuous dynamics inference?} Rather than merely constraining individual transport pairs, we seek to extract a coherent deformation from available correspondences that informs transport throughout the state space, including cells whose lineage knowledge is unavailable.

Inspired by coupled optimal transport (COT) for landmark-guided distribution matching \cite{gu2026coupledoptimaltransportlandmark}, we introduce COT flow matching (\textbf{COT-FM}), a mathematical and computational framework for knowledge-informed dynamics inference from partially paired population snapshots. The key idea is to couple transport coupling with a deformation field informed by prior correspondences. We extend this principle to continuous time by developing a dynamic formulation of COT, in which the transport action measures deviations from deformation-induced reference motion. Building on its static-dynamic equivalence, we further develop a simulation-free flow matching algorithm for learning the resulting dynamics.

Our main contributions are summarized as follows:
\begin{itemize}
    \item Theoretically, we bridge correspondence-informed static transport and continuous dynamics by developing a dynamic COT formulation and establishing its static-dynamic equivalence.
    \item Algorithmically, we propose COT-FM, a simulation-free learning framework for learning the optimal COT flow from partially paired observations.
    \item Empirically, we demonstrate that COT-FM reconstructs lineage-consistent dynamics from partially paired snapshots and more effectively generalizes clonal lineage knowledge to cells from unseen clonal lineages.
\end{itemize}

\section{Related works}
\label{sec:related works}
\paragraph{Dynamic OT-based trajectory inference.}
Dynamic OT provides a principled variational framework for reconstructing continuous population dynamics \citep{trajectorynet,mioflow}. This framework has been extended to accommodate stochastic dynamics through Schr\"odinger bridges \citep{SBsurvey,debortoli2024sbf,UDSB}, population growth and death through unbalanced OT \citep{TIGON,DeepRUOT}, and more general geometric and physical priors \citep{action_matching,kapusniak2024metric}. Recent flow matching approaches further enable simulation-free learning of such dynamics \citep{cfm_tong,tong2023simulationfree,wfr_fm,USB}. Complementary to these developments, COT-FM models a deformation field to naturally incorporate prior correspondence knowledge into the dynamic OT formulation.

\paragraph{Lineage-aware trajectory inference.}
Existing lineage-aware methods primarily exploit lineage knowledge to estimate static cellular correspondences through ancestral state reconstruction \citep{forrow2021lineageot}, clonal constraints \citep{wang2022cospar}, or lineage structure preservation \citep{moslin2024}. Recent approaches also tried to incorporate lineage knowledge into continuous time dynamical models \citep{sun2026tracingflow,lu2026lotus}. In contrast, COT-FM offers an OT-principled approach to lineage-aware dynamics inference, in which lineage knowledge informs both cellular correspondences and continuous dynamics within a unified variational transport framework.

\paragraph{Optimal transport with correspondence priors.}
Incorporating prior correspondences into OT has been explored through transport constraints and cost modifications. Keypoint-guided OT \citep{gu2026keypoint} preserves geometric relations between samples and annotated keypoints to guide unknown correspondences. Coupled OT \citep{gu2026coupledoptimaltransportlandmark} incorporates correspondences by jointly optimizing a deformation field and a transport plan. These studies primarily focus on static OT. In contrast, COT-FM generalizes COT to continuous time dynamics, allowing principled interpolation at unseen time points.

\section{Preliminaries}
\label{sec:preliminaries}
\paragraph{Modeling Single-Cell Dynamics via Continuous Probability Flow.}
Let $\mathcal{X}=\mathbb{R}^d$ denote the cell state space, where $x\in\mathcal{X}$ represents the state of a cell. At time $t$, the observed cells form a point cloud in the state space. We regard these cells as samples from the underlying time-dependent distribution $\mu_t$. \(\mu_t\) is assumed to have sufficient regularity.

At single-cell level, to describe the evolution of cell states over time, we introduce a time-dependent velocity field $v_t:\mathcal{X}\to\mathbb{R}^d$. Given an initial state $x_0\sim\mu_0$, the modeled cell state evolves according to the ordinary differential equation
\begin{equation}
    \frac{dx_t}{dt}=v_t(x_t).
    \label{eq:cell-state-ode}
\end{equation}
At population-level, the evolution of \(\mu_t\) then satisfies the continuity equation in the weak sense under sufficient regularity conditions:
\begin{equation}
    \partial_t\mu_t+\nabla_x\cdot(\mu_t v_t)=0.
    \label{eq:continuity-equation}
\end{equation}
In the context of single-cell dynamics inference, we are given point clouds \(\{x_i^{(t_k)}\}_{i=1}^{n_k}\) at discrete time points \(t_1,\ldots,t_K\). These observations can be represented as empirical measures of the underlying time-dependent population distribution \(\mu_t\):
\begin{equation}
    \hat{\mu}_{t_k}=\frac{1}{n_k}\sum_{i=1}^{n_k}\delta_{x_i^{(t_k)}}.
\end{equation}
The goal of dynamics inference is to reconstruct the underlying continuous-time dynamics of \(\mu_t\) from these unpaired population snapshots. When additional lineage knowledge, such as lineage barcodes, is available, partial correspondences between cells across time points can be established. For instance, cells sharing the same barcode originate from a common ancestor and are therefore expected to be matched within the same lineage during transport. These provide many-to-many correspondence information at the clonal level. Our goal is to incorporate such prior knowledge of correspondences into the OT-based dynamics inference framework.

\paragraph{Static and Dynamic Optimal Transport.}
Let $\mu_0$ and $\mu_1$ be two probability distributions on $\mathcal{X}=\mathbb{R}^d$. Define the set of couplings:
\(\Pi(\mu_0,\mu_1)=\bigl\{\pi\in\mathcal{P}(\mathcal{X}^2):(\operatorname{pr}_1)_{\#}\pi=\mu_0,(\operatorname{pr}_2)_{\#}\pi=\mu_1\bigr\}.\)
Here, $\mathcal{P}(\mathcal{X}^2)$ is the set of probability distributions over $\mathcal{X}^2$, and the maps $\operatorname{pr}_1$ and $\operatorname{pr}_2$ denote the projections onto the first and second coordinates, respectively.

Given a transport cost function $c:\mathcal{X}\times\mathcal{X}\to\mathbb{R}_{\geq 0}$, the static optimal transport \citep{kantorovich1942translocation} is defined as
\begin{equation}
    \operatorname{OT}(\mu_0,\mu_1)
    =\inf_{\pi\in\Pi(\mu_0,\mu_1)}
    \int_{\mathcal{X}^2}c(x,y)\,d\pi(x,y)
    \label{eq:static-ot}
\end{equation}
The cost $c(x,y)$ measures the cost of transporting a unit of mass from state $x$ to state $y$. The OT problem seeks a coupling that minimizes the total transport cost. When $\mu_0$ and $\mu_1$ have finite second moments and the cost is chosen as $c(x,y)=\|x-y\|^2$, the optimal value of the static transport problem is also known as the squared $2$-Wasserstein distance:
\begin{equation}
    W_2^2(\mu_0,\mu_1)
    =\inf_{\pi\in\Pi(\mu_0,\mu_1)}
    \int_{\mathcal{X}\times\mathcal{X}}\|x-y\|^2\,d\pi(x,y).
    \label{eq:wasserstein-distance}
\end{equation}
The BB-form \citep{benamou2000computational} gives the equivalent dynamic OT formulation:
\begin{equation}
\begin{aligned}
    W_2^2(\mu_0,\mu_1)
    &=\inf_{\mu_t,v_t}\int_0^1\int_{\mathcal{X}}
    \|v_t(x)\|^2\,d\mu_t(x)dt\\
    \text{s.t.}\quad &\partial_t\mu_t+\nabla\cdot(\mu_t v_t)=0,\\
    &\mu_{t=0}=\mu_0,\quad \mu_{t=1}=\mu_1.
\end{aligned}
\label{eq:dynamic-ot}
\end{equation}
Given the endpoint marginals, dynamic OT seeks a continuous probability flow that minimizes the kinetic energy of the evolution.

\paragraph{Flow Matching.}
Flow matching (FM) \citep{cfm_lipman} learns a continuous probability flow by regressing a marginal velocity field. Given $\mu_0$, $\mu_1$, and a coupling $\pi\in\Pi(\mu_0,\mu_1)$, let $(x_0,x_1)\sim\pi$ denote an endpoint pair. For each endpoint pair, a conditional probability path is constructed to connect the two endpoints. Marginalizing these conditional paths according to $\pi$ yields a marginal probability path $\mu_t$ connecting $\mu_0$ and $\mu_1$. 

Let $v_t$ be the velocity field that generates the evolution of $\mu_t$. FM parametrizes a neural network $v_\theta(t,x)$ to approximate $v_t(x)$ by minimizing a regression objective
\begin{equation}
    \mathcal{L}_{\mathrm{FM}}(\theta)
    =\mathbb{E}_{\substack{t\sim\mathcal{U}[0,1]\\x\sim\mu_t}}
    \left[\|v_\theta(t,x)-v_t(x)\|^2\right].
    \label{eq:fm-loss}
\end{equation}
Since $v_t(x)$ and $\mu_t$ are often difficult to obtain directly, conditional flow matching (CFM) instead uses a tractable conditional training objective. For a conditional path starting at $x_0$ and ending at $x_1$, let $\mu_t(x|x_0,x_1)$ and $v_t(x|x_0,x_1)$ denote its conditional path and the conditional velocity field which generates the conditional path. The relation between the conditional dynamics and the marginal dynamics is \(v_t(x)=\mathbb{E}_{\pi}\left[v_t(x_t|x_0,x_1)|x_t=x\right].\)The CFM objective is
\begin{equation}
\begin{aligned}
    \mathcal{L}_{\mathrm{CFM}}(\theta)
    =\mathbb{E}_{\substack{t\sim\mathcal{U}[0,1]\\
        (x_0,x_1)\sim\pi\\x\sim\mu_t(\cdot\mid x_0,x_1)}}
    \bigl[\|v_\theta(t,x)-v_t(x|x_0,x_1)\|^2\bigr].
\end{aligned}
\label{eq:cfm-loss}
\end{equation}
The FM and CFM objectives have the same gradient with respect to $\theta$. Therefore, a parameterized velocity field $v_\theta(t,x)$ can be trained to approximate $v_t(x)$ using CFM.

Following \citep{cfm_tong}, the dynamic OT (\ref{eq:dynamic-ot}) can be solved through flow matching. Let $\pi$ be the optimal coupling of the corresponding static OT (\ref{eq:wasserstein-distance}), and consider the linear conditional path \(x_t=(1-t)x_0+tx_1,\dot{x}_t=x_1-x_0\). The resulting marginal probability path $\mu_t$ and velocity field $v_t$ jointly solve the dynamic OT problem \eqref{eq:dynamic-ot}.

\paragraph{Static Coupled Optimal Transport.}
To incorporate prior correspondence knowledge into the static OT formulation, \citep{gu2026coupledoptimaltransportlandmark} introduced the coupled OT (COT) framework. Let $\mathcal{S}=\{(x_i,y_i)\}_{i=1}^{m}$ denote $m$ landmark pairs, where $x_i$ and $y_i$ are corresponding states in the initial and target populations, respectively, and $\Delta_i^{\mathrm{lm}}=y_i-x_i$ is the displacement associated with the $i$-th pair. Intuitively, \(x_i\) is known to be transported to \(y_i\) in prior.

To model these known landmarks, they first defined a deformation field $u:\mathcal{X}\to\mathcal{X}$. \(u(x)\) represents the displacement of particle \(x\) under a certain transport. COT encourages the consistency between \(u\) the landmarks by penalizing the discrepancy between $u(x_i)$ and $\Delta_i^{\mathrm{lm}}$. A deformation induced transport map \(T_u(x)=x+u(x)\) is also defined. To encourage a coupling consistent to the deformation, COT then jointly optimizes the coupling $\pi$ and deformation field $u$ by minimizing the following COT objective
\begin{equation}
\begin{aligned}
&\inf_{\substack{\pi\in\Pi(\mu_0,\mu_1)\\u\in\mathcal U}}\mathcal{F}(\pi,u):=\\
&\int_{\mathcal{X}^2}\Big[(1-\alpha)c(x,y)+\alpha h(T_u(x)-y)\Big]\,d\pi(x,y)\\
&+\sum_{i=1}^{m}\omega_i\rho\bigl(u(x_i)-\Delta_i^{\mathrm{lm}}\bigr)+\text{Reg}(u).
\end{aligned}
\label{eq:cot-objective}
\end{equation}
Here, $\text{Reg}(u)$ is a deformation regularizer that encourages spatially coherent deformations, for example the elastic energy in their original work. $\mathcal U$ is some set of admissible deformation fields, $c(x,y)$ is the transport cost, and $h(T_u(x)-y)$ term measures the discrepancy between the target $y$ and the deformation induced target $T_u(x)$, encouraging the consistency between \(\pi\) and \(u\). The function $\rho$ measures the discrepancy between the deformation field and the observed landmarks, encouraging their consistency, and $\omega_i$ is the corresponding weight. The parameter $\alpha\in[0,1]$ balances the transport cost and the deformation consistency cost, serving as some confidence about the landmark knowledge.

Choose $c(x,y)=\|x-y\|^2$, $h(z)=\rho(z)=\|z\|^2$, and define the partial deformation map \(T_u^\alpha(x)=x+\alpha u(x)\). The static COT problem can be written in the equivalent form \(\inf_{\pi,u}\mathcal F(\pi,u)=\inf_{u\in\mathcal U}\mathcal J(u)\) where
\begin{equation}
\begin{aligned}
\mathcal J(u)={}&W_2^2\bigl((T_u^\alpha)_{\#}\mu_0,\mu_1\bigr)+\alpha(1-\alpha)\int_{\mathcal{X}}\|u(x)\|^2\,d\mu_0(x)\\
    &+\sum_{i=1}^{m}\omega_i\left\|u(x_i)-\Delta_i^{\mathrm{lm}}\right\|^2+\text{Reg}(u).
\end{aligned}
\label{eq:cot-equivalent-objective}
\end{equation}
Here, $(T_u^\alpha)_{\#}\mu_0$ denotes the distribution obtained by pushing the initial distribution forward through $T_u^\alpha$. Intuitively, this equivalent formulation says that, from a mathematical perspective, a COT can be decomposed into two steps: first partially transporting under the guidance of the deformation field \(u\) with confidence \(\alpha\), and then aligning the unaligned distribution through standard \(W_2\) OT.

\section{Dynamic Coupled Optimal Transport}
\label{sec:theory}
\label{sec:dynamic-cot}
\begin{figure*}[t]
    \centering
    \includegraphics[width=0.8\textwidth]{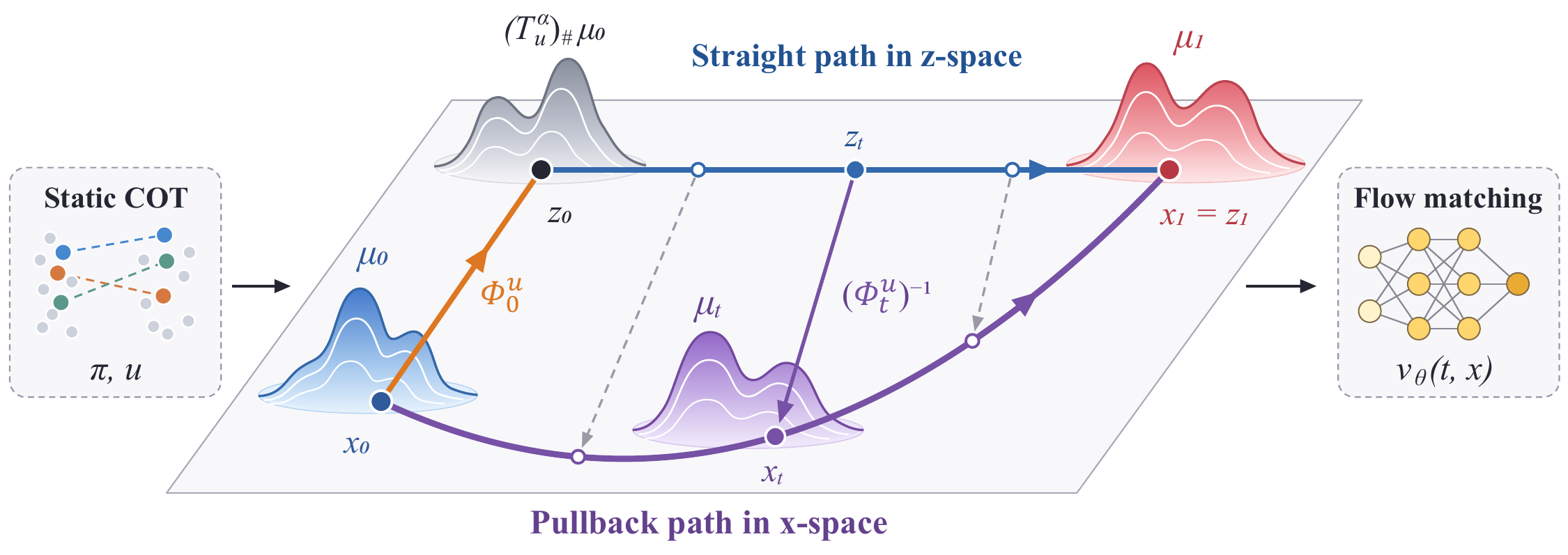}
    \caption{COT-FM overview.}
    \label{fig:figure1}
\end{figure*}

Analogous to dynamic OT \citep{benamou2000computational} where coupling tells how much mass to transport from \(x\) to \(y\), and conditional path tells how mass are actually transported, we propose a dynamic COT formulation by designing a suitable conditional path. Based on it, we generalized the classical static-dynamic equivalence in OT \citep{benamou2000computational} to the COT setting. Analogous to OT-CFM \citep{cfm_tong}, we also designed a flow matching framework for efficiently solving the dynamic COT problem. An overview can be found in Figure \ref{fig:figure1}. 

\subsection{Pullback Conditional Path}
\label{sec:pullback-path}
$\mathcal{J}(u)$ introduced above \eqref{eq:cot-equivalent-objective} contains the Wasserstein cost between the partially deformed distribution $(T_u^\alpha)_{\#}\mu_0$ and the target distribution $\mu_1$. We consider the OT path between these two distributions and use a coordinate transformation to pull it back to the original state space.

Suppose that a coupling $\pi$ and a deformation field $u$ are given, and take an endpoint pair $(x_0,x_1)\sim\pi$. Mathematically, \(x_0\) is first deformed to \(z_0=T_u^\alpha(x_0)\), and then transported to \(z_1=x_1\). Since, $(T_u^\alpha)_{\#}\mu_0$ is transported to \(\mu_1\) by standard dynamic OT, the conditional path in the deformed \(z\)-space should be \(z_t=(1-t)z_0+tz_1.\) 

However, in practice, we need a conditional path in the \(x\)-space, where the two separated mathematical processes, the partial deformation and the dynamic OT, carry out simultaneously in time. In order to do that, we pull the conditional path in \(z\)-space by a time-dependent deformation map
\begin{equation}
\Phi_t^u
=(1-t)T_u^\alpha+t\,\mathrm{Id}.
\label{eq:time-map}
\end{equation}
The family $\Phi_t^u$ linearly interpolates between the partial
deformation map $T_u^\alpha$ and the identity map, satisfying
$\Phi_0^u=T_u^\alpha$ and $\Phi_1^u=\mathrm{Id}$. Therefore, $z_0 = \Phi_0^u(x_0)$ and $z_1 = \Phi_1^u(x_1)$. Naturally, when \(\Phi_t^u\) is invertible for all \(t\in[0,1]\), we pull it back by 
\begin{equation}
x_t=(\Phi_t^u)^{-1}(z_t)
\label{eq:pullback-path}
\end{equation}

\begin{theorem}[Pullback conditional path and velocity]
\label{thm:pullback-path}
Let $u\in C^1(\mathbb R^d;\mathbb R^d)$ and suppose that $\Phi_t^u$ is a $C^1$ diffeomorphism of $\mathbb R^d$ for every $t\in[0,1]$. The pullback path \eqref{eq:pullback-path} connects $x_0$ to $x_1$. Writing the space Jacobian
\begin{equation}
M_t(x):=D\Phi_t^u(x)=I+\alpha(1-t)Du(x),
\label{eq:jacobian}
\end{equation}
the corresponding conditional velocity is
\begin{equation}
v_t(x_t|x_0,x_1)=M_t(x_t)^{-1}
\left[x_1-T_u^\alpha(x_0)+\alpha u(x_t)\right].
\label{eq:pullback-velocity}
\end{equation}
\end{theorem}
The derivation is given in Appendix~\ref{app:pullback}. We discuss how to guarantee the invertibility of \(\Phi_t^u\) in section \ref{sec:workflow}. 

\subsection{Static--Dynamic Equivalence}
\label{sec:dynamic-equivalence}
Define a Lagrangian induced by \(u\)
\begin{equation}
L_u(t,x,v):=\|M_t(x)v-\alpha u(x)\|^2.
\label{eq:dynamic-cost}
\end{equation}

Given $\mu_0$, $\mu_1$, and a set $\mathcal U_{\mathrm{inv}}$ of admissible deformation fields such that \(\Phi_t^u\) is always invertible, define the \textbf{dynamic COT} problem as
\begin{equation}
\begin{aligned}
\inf_{\substack{u\in\mathcal U_{\mathrm{inv}}\\\mu_t,v_t}}
\quad &\int_0^1\int_{\mathcal X}
L_u(t,x,v_t(x))\,d\mu_t(x)dt\\
&+\alpha(1-\alpha)\int_{\mathcal X}\|u(x)\|^2\,d\mu_0(x)\\
&+\mathcal L_{\mathrm{lm}}(u)+\text{Reg}(u),\\
\text{s.t.}\quad
&\partial_t\mu_t+\nabla\cdot(\mu_t v_t)=0,\\
&\mu_{t=0}=\mu_0,\qquad \mu_{t=1}=\mu_1.
\end{aligned}
\label{eq:dynamic-problem}
\end{equation}
Intuitively, the motion of a particle \(x\) consists of two parts: the deformation of the underlying space, and the motion relative to this space. Only the latter is considered to consume energy. From this perspective, the action above aims to minimize the kinetic energy of the relative motion. The detailed calculation and discussion are left to Appendix \ref{sec:interpretation of dynamic cost}. 

Let $\mathcal G(u,\mu_t,v_t)$ denote the dynamic objective in \eqref{eq:dynamic-problem}, and $\mathcal A(\mu_0,\mu_1)$ denote the set of distribution paths and velocity fields satisfying its constraints. We then prove the equivalence between the static COT \eqref{eq:cot-objective} and dynamic COT \eqref{eq:dynamic-problem}.

\begin{theorem}[Static--dynamic equivalence]
\label{thm:static-dynamic}
Let the static COT objective $\mathcal F$ be defined in Eq.~\eqref{eq:cot-objective} and the dynamic COT objective $\mathcal G$ as above. Suppose that, for every $u\in\mathcal U_{\mathrm{inv}}$, the map $\Phi_t^u$ and its inverse satisfy the required invertibility and regularity conditions. Then
\begin{equation}
\inf_{\substack{\pi\in\Pi(\mu_0,\mu_1)\\u\in\mathcal U_{\mathrm{inv}}}}
\mathcal F(\pi,u)
=
\inf_{\substack{u\in\mathcal U_{\mathrm{inv}}\\(\mu_t,v_t)\in\mathcal A(\mu_0,\mu_1)}}
\mathcal G(u,\mu_t,v_t).
\label{eq:static-dynamic-equivalence}
\end{equation}
\end{theorem}

The optimal solution of the static COT can also be used to construct the optimal solution of the dynamic COT.

\begin{proposition}[Construction of optimal dynamic solution]
\label{prop:optimal-dynamic-construction}
Suppose that $(\pi^*,u^*)$ is an optimal solution of the static COT problem over $\mathcal U_{\mathrm{inv}}$. For an endpoint pair $(x_0,x_1)\sim\pi^*$, let $x_t$ be the pullback conditional path constructed in Section~\ref{sec:pullback-path} using $u^*$. Define the corresponding marginal distribution and velocity field by
\begin{equation}
    \mu_t=\operatorname{Law}(x_t),
    \quad
    v_t(x)=\mathbb{E}_{\pi^*}
    \left[v_t(x_t|x_0,x_1)|x_t=x\right].
    \label{eq:optimal-dynamic-path-velocity}
\end{equation}
Under suitable conditions, $(u^*,\mu_t,v_t)$ is an optimal solution of the dynamic COT problem, and
\begin{equation}
    \mathcal{G}(u^*,\mu_t,v_t)
    =
    \mathcal{F}(\pi^*,u^*).
    \label{eq:optimal-dynamic-objective}
\end{equation}
\end{proposition}

The theorem and proposition above provide a dynamic form, or say a BB-form, for the COT problem. Its optimal solution is constructed by the static optimal solution and the pullback conditional path. The proofs are left to Appendix \ref{app:equivalence}, \ref{app:marginal velocity}.

\subsection{Pullback Flow Matching}
\label{sec:pullback-fm}
Let $(\pi,u)$ be an optimal solution of the static COT problem. By Proposition~\ref{prop:optimal-dynamic-construction}, the corresponding optimal velocity field of the dynamic COT problem can be learned by conditional flow matching. We parameterized a neural network $v_\theta(t,x)$ and optimize the CFM objective
\begin{equation}
\begin{aligned}
&\mathcal L_{\mathrm{CFM}}(\theta)=\\&\mathbb{E}_{\substack{t\sim\mathcal U[0,1]\\(x_0,x_1)\sim\pi}}\|v_\theta(t,x_t)-M_t(x_t)^{-1}
\big(x_1-T_u^\alpha(x_0)+\alpha u(x_t)\big)\|^2.
\label{eq:pullback-cfm}
\end{aligned}
\end{equation}
Since computing $M_t(x_t)^{-1}$ directly may be inefficient, we instead consider the JVP objective
\begin{equation}
\begin{aligned}
&\mathcal L_{\mathrm{JVP}}(\theta)
=\\
&\mathbb E_{\substack{t\sim\mathcal U[0,1]\\(x_0,x_1)\sim\pi}}
\big\|M_t(x_t)v_\theta(t,x_t)
-\big(x_1-T_u^\alpha(x_0)+\alpha u(x_t)\big)\big\|^2.
\end{aligned}
\label{eq:jvp-loss}
\end{equation}
This can be viewed as training a velocity model in the deformed \(z\)-space via flow matching, and pulling it back. The product $M_t(x)v_\theta(t,x)$ can be efficiently evaluated using the Jacobian--vector product. The following result relates the two objectives.

\begin{theorem}[Optimal velocity of CFM and JVP]
\label{thm:jvp-cfm}
For a given deformation field $u$ and coupling $\pi$, under sufficient regularity conditions, the CFM and JVP objectives have the same optimal velocity field.
\end{theorem}
The proof and detailed conditions are given in Appendix~\ref{app:jvp}. In summary, we have developed a dynamic COT formulation \eqref{eq:dynamic-problem}, proved its equivalence with the static COT \citep{gu2026coupledoptimaltransportlandmark}, and designed a flow matching framework for solving the dynamic COT probability flow.

\section{Workflow of COT-FM}
\label{sec:workflow}
\subsection{Landmark construction}
In scRNA-seq datasets with barcode information, the prior correspondence knowledge is not one-to-one, but many-to-many. Let \(\{x_i^{(b)}\}_{i=1:n_b}\) and \(\{y_j^{(b)}\}_{j=1:m_b}\) denote the cells sharing the same barcode \(b\) at time 0, 1, respectively. This barcode information only tells us that \(\{x_i^{(b)}\}_{i=1:n_b}\) and \(\{y_j^{(b)}\}_{j=1:m_b}\) are corresponded, but no landmarks are explicitly given. Therefore, we first construct the landmarks.

A natural way to encourage the known correspondence is to first compute discrete OT couplings \(\gamma^{(b)}\in\mathbb{R}^{n_b\times m_b}\) between \(\{x_i^{(b)}\}_{i=1:n_b}\) and \(\{y_j^{(b)}\}_{j=1:m_b}\) for all barcodes \(b=1,2,\cdots,B\), then regress the deformation field \(u\) by minimizing the coupling weighted regression objective
\begin{equation}
\label{eq:coupling-weighted-regression}
\sum_{b=1}^B\sum_{i=1}^{n_b}\sum_{j=1}^{m_b}\gamma^{(b)}_{ij}\left\|u(x_i^{(b)})-(y_j^{(b)}-x_i^{(b)})\right\|^2.
\end{equation}
Here, \(\sum_{i=1}^{n_b}\gamma_{ij}^{(b)}=\frac{1}{m_b},\sum_{j=1}^{m_b}\gamma_{ij}^{(b)}=\frac{1}{n_b}\). By direct calculation, \eqref{eq:coupling-weighted-regression} equals to
\begin{equation}
\label{eq:barycenter-regression}
\sum_{b=1}^B\sum_{i=1}^{n_b}\frac{1}{n_b}\left\|u(x_i^{(b)})-(n_b\sum_{j=1}^{m_b}\gamma^{(b)}_{ij}y_j^{(b)}-x_i^{(b)})\right\|^2+C.
\end{equation}
where \(C\) is a constant independent to \(u\). Therefore, it is equivalent to construct \(\{(x_i^{(b)},n_b\sum_{j=1}^{m_b}\gamma^{(b)}_{ij}y_j^{(b)})\}\) as landmarks. 

In summary, we first compute OT couplings inside each barcode \(b\), and compute the coupling induced barycenters \(\bar{y}_i^{(b)}=n_b\sum_{j=1}^{m_b}\gamma^{(b)}_{ij}y_j^{(b)}\) for each \(x_i^{(b)}\), then construct landmarks as \(\{(x_i^{(b)},\bar{y}_i^{(b)})\}\).

\subsection{Invertible deformation neural network}
In order to guarantee the invertibility of \(\Phi_t^u\), we parameterize a neural network \(S_\phi(x)\) to approximate the partial deformation map \(T_u^{\alpha}\). That is \(u_\phi(x)=\frac{S_\phi(x)-x}{\alpha}\). Particularly, we separated \(S_\phi\)'s linear and non-linear parts as
\begin{equation}
\label{eq:NN}
S_\phi(x)=Ax+b+g_\phi(x).
\end{equation}
By direct calculation, the Jacobian of \(\Phi_t^{u_\phi}(x)\) is
\begin{equation}
tI+(1-t)A+(1-t)Dg_\phi(x).
\end{equation}
Let \(B_t=tI+(1-t)A,m_A=\inf_{0\le t\le 1}\sigma_{min}(B_t)\) where \(\sigma_{min}(B_t)\) is the minimal singular value of \(B_t\). To guarantee the invertibility, it is sufficient to keep \(\text{Lip}(g)<m_A\). In practice, we first initialize the linear part \(Ax+b\) by regressing the landmarks \(\{(x_i,y_i)\}_{i=1:m}\).
\begin{equation}
\min_{A,b}\sum_{i=1}^m\|Ax_i+b-[(1-\alpha)x_i+\alpha y_i]\|^2+\rho\Vert A-I\Vert_F^2   
\end{equation}
\(\rho\) is a regularization weight. Given some positive threshold \(1>\delta>0\), if \(m_A<\delta\), we further shrink \(A\) toward the identity \(I\) by \(A\leftarrow \frac{1}{2}(A+I)\) until \(m_A\ge\delta>0\).

After that, we fix \(A\) in the following procedure. From now on, \(m_A\) becomes a constant. Choose some constant \(0<\kappa<1\), we parameterize 
\begin{equation}
g_\phi(x)=\kappa m_A \times \text{NN}_{\phi}(x).
\end{equation}
To make \(\text{Lip}(g)<m_A\), we use \(tanh\) as activation function. Since \(tanh\) has Lipschitz constant \(1\), it is sufficient to keep the 2-norm of weight matrices in each layer no larger than \(1\). This can be realized by adding a spectral norm projection step after each gradient step during optimization. Specifically, for a matrix \(W\), we first compute its singular value decomposition (SVD) \(W=U\Sigma V^{\mathrm{T}}\), then clip all singular values which larger than \(1\) to \(1\). The projected matrix \(\tilde{W}\) then has 2-norm no larger than 1. These will keep \(\text{Lip}(g)\le\kappa m_A<m_A\). For more details, see \ref{app:invertible}.

\subsection{Solve COT coupling by alternating optimization}
As carefully studied by \citep{gu2026coupledoptimaltransportlandmark}, the optimal COT coupling and deformation field can be optimized by alternating optimization. We briefly described the alternating scheme. Fixing \(u\) in (\ref{eq:cot-objective}), it reduces to a standard OT problem 
\begin{equation}
\begin{aligned}
&\inf_{\pi}\int_{\mathcal{X}^2}\Big[(1-\alpha)\Vert x-y\Vert^2+\alpha \Vert T_u(x)-y\Vert^2\Big]\,d\pi(x,y)\\
\end{aligned}
\label{eq:ot-step}
\end{equation}
which can be efficiently solved by POT package \citep{pot}. Fixing \(\pi\), it reduces to 
\begin{equation}
\begin{aligned}
\inf_{u}\alpha\int_{\mathcal{X}^2}\Vert T_u(x)-y\Vert^2d\pi(x,y)+\sum_{i=1}^{m}\omega_i\Vert u(x_i)-\Delta_i^{\mathrm{lm}}\Vert^2.
\end{aligned}
\label{eq:u-step}
\end{equation}
where simply use \(\text{Reg}(u)=0\). This is a quadratic functional of \(u\). Since it is not convex to network parameters, we optimize it by Adam. After each Adam step, we also do spectral norm projection to maintain the invertibility.

\subsection{Flow matching}
Having \(\pi,u_\phi\), we then parameterized a velocity network \(v_\theta(t,x)\) and train it by flow matching using the JVP objective (\ref{eq:jvp-loss}). In such a training procedure, we need to sample \(x_t\). Given \(x_0,x_1\), we first compute \(z_0=\Phi_0^{u_\phi}(x_0), z_1=x_1\), and sample \(z_t=(1-t)z_0+tz_1\). \(x_t\) can be then obtained by solving \(\Phi_t^{u_\phi}(x_t)=z_t\). By direct calculation, it is equivalent to
\begin{equation}
x_t=B_t^{-1}\Big(z_t-(1-t)(g_\phi(x_t)+b)\Big).
\end{equation}
We solve it by fixed point iteration
\begin{equation}
\label{eq:fixed-point-iteration}
x_t^{(s+1)}=B_t^{-1}\Big(z_t-(1-t)(g_\phi(x_t^{(s)})+b)\Big)
\end{equation}
with initial value \(x_t^{(0)}=B_t^{-1}\Big(z_t-(1-t)b\Big)\). For each \(t\), the LU decomposition of \(B_t\) is precomputed and used in each iteration. The next proposition studies the convergence and stop criteria of this iteration scheme.
\begin{proposition}
\label{prop:fixed-point-iteration}
Let \(x_t^\star\) be the true solution \(\Phi_t^{u_\phi}(x_t^\star)=z_t\), the fixed point iteration linearly converges.
\begin{equation}
\label{eq:linear-convergence}
\Vert x_t^{(s+1)}-x_t^\star\Vert\le\kappa(1-t)\Vert x_t^{(s)}-x_t^\star\Vert
\end{equation}
The error can be estimated through the residual.
\begin{equation}
\label{eq:residual-estimation}
\Vert x-x_t^\star\Vert\le\frac{\Vert \Phi_t^{u_\phi}(x)-z_t\Vert}{m_A(1-\kappa(1-t))}
\end{equation}
\end{proposition}
Therefore, given a convergence tolerance \(\epsilon>0\), we stop the iteration when \(\Vert \Phi_t^{u_\phi}(x_t^{(s)})-z_t\Vert\le m_A(1-\kappa(1-t))\epsilon\). The proof is left to Appendix \ref{app:fixed-point-iteration}. For the detailed pseudocode of the COT-FM pipeline, please see Appendix \ref{sec:pseudocode}.


\section{Experiments}
\label{sec:experiments}
To evaluate COT-FM’s ability to reconstruct continuous-time dynamics from partially paired snapshots, we conduct experiments on synthetic datasets and real world scRNA-seq datasets with lineage barcodes. \ref{sec:toy data} validates COT-FM on synthetic datasets. In \ref{sec:full barcode}, with all barcodes available, we show that COT-FM reconstructs more lineage-consistent dynamics than methods designed for unpaired snapshots without lineage knowledge, including OT-CFM \citep{cfm_tong}, WFR-FM \cite{wfr_fm}, and Action Matching (AM) \citep{action_matching}. In \ref{sec:partial barcode}, with only a subset of barcodes available during training, we demonstrate improved generalization to unseen barcodes compared with lineage-informed dynamic OT baselines, including Lineage-aware OT-CFM (L-OT-CFM, adopted from \citep{sun2026tracingflow}), sOT \citep{supervisedOT}, LOTUS \citep{lu2026lotus}, and Moslin-FM (extended on \citep{moslin2024}). For all experiment results tables, best and second-best results are bold and underlined. We report mean and standard deviation over 5 runs.

\subsection{COT-FM reconstructs better synthetic dynamics}
\label{sec:toy data}

We simulate two synthetic datasets, Branching and Convergence, each containing five time points and lineage barcodes. For each dataset, we perform a hold out experiment, training on the first and fifth time points and evaluating on the unseen three time point. We compute the mean \(W_2\) between predicted and true distribution (Population \(W_2\)) at the held out time points to assess the \textbf{accuracy of the distribution matching}. We also use barcode information to evaluate \textbf{lineage consistency}. For each clonal barcode \(b\), we evolve the corresponding cells from the first under the inferred dynamics. We then compute the mean \(W_2\) distance between their predicted distribution and the ground truth distribution of cells carrying barcode \(b\) at the unseen time points, and report the root mean square (RMS) across barcodes and time points (Clone \(W_2\)). Details are provided in \ref{app:metrics}.

Adopted from \citep{sun2026tracingflow}, L-OT-CFM incorporates lineage knowledge into OT-CFM by modifying the OT cost matrix. Costs between cells with different barcode are scaled up. This provides a direct way to encode lineage knowledge into OT. Moslin \citep{moslin2024} is a static OT method designed for lineage-tracing data. We use its coupling with straight conditional paths to train a flow matching model, yielding Moslin-FM as a straightforward dynamic extension. COT-straight uses the COT coupling but replaces the pullback conditional paths with straight paths. Further details of these baselines are provided in \ref{app:baselines}.

\begin{table}[ht]
  \centering
  \caption{Hold out experiments on synthetic data with all barcodes available.}
  \label{tab:toy-data}
  \resizebox{\columnwidth}{!}{%
  \begin{tabular}{@{}lcccc@{}}
    \toprule
     & \multicolumn{2}{c}{Branching} & \multicolumn{2}{c}{Convergence} \\
    \cmidrule(lr){2-3}\cmidrule(lr){4-5}
    Method & \shortstack{Population $W_2$\\($\downarrow$)} & \shortstack{Clone $W_2$ \\($\downarrow$)} & \shortstack{Population $W_2$\\($\downarrow$)} & \shortstack{Clone $W_2$ \\($\downarrow$)} \\
    \midrule
    OT-CFM & $0.150\!\pm\!0.000$ & $0.178\!\pm\!0.002$ & $0.155\!\pm\!0.001$ & $0.168\!\pm\!0.001$ \\
    L-OT-CFM & $0.148\!\pm\!0.000$ & $0.161\!\pm\!0.001$ & $0.148\!\pm\!0.000$ & $\underline{0.153\!\pm\!0.000}$ \\
    WFR-FM & $\underline{0.138\!\pm\!0.001}$ & $0.168\!\pm\!0.002$ & $\underline{0.142\!\pm\!0.001}$ & $0.154\!\pm\!0.001$ \\
    AM & $0.511\!\pm\!0.005$ & $0.558\!\pm\!0.004$ & $0.647\!\pm\!0.001$ & $0.689\!\pm\!0.004$ \\
    Moslin-FM & $0.148\!\pm\!0.001$ & $0.177\!\pm\!0.002$ & $0.153\!\pm\!0.001$ & $0.164\!\pm\!0.001$ \\
    \midrule
    COT-straight & $0.148\!\pm\!0.000$ & $\underline{0.159\!\pm\!0.001}$ & $0.152\!\pm\!0.000$ & $0.158\!\pm\!0.001$ \\
    COT-FM & $\mathbf{0.050\!\pm\!0.001}$ & $\mathbf{0.068\!\pm\!0.002}$ & $\mathbf{0.123\!\pm\!0.004}$ & $\mathbf{0.129\!\pm\!0.006}$ \\
    \bottomrule
  \end{tabular}%
  }
\end{table}

As shown in Table \ref{tab:toy-data}, COT-FM achieves the lowest distribution matching error and the strongest consistency with lineage knowledge. Its substantial improvement over COT-straight also highlights the contribution of the pullback conditional path. Ablations on real data are in \ref{app:ablation}. These results demonstrate that COT-FM effectively incorporates lineage barcodes to reconstruct continuous time dynamics from partially paired snapshots.

\subsection{COT-FM reconstructs lineage-consistent dynamics}
\label{sec:full barcode}
We further evaluate COT-FM on two real world datasets with lineage barcodes. To more comprehensively assess the consistency of the inferred dynamics with lineage knowledge, we introduce three additional metrics. Clone Energy quantifies the statistical discrepancy between predicted and observed descendant distributions within each clone, using energy distance and averaging across clones. Normalized rank measures how highly a clone’s true descendants rank among all candidate clones by distributional similarity to its predicted descendants. Scores range from 0 to 1, with higher values indicating better identification of the correct descendants. Fate JS measures the Jensen-Shannon divergence between predicted and observed cell-type proportions within each clone. Lower values indicate more accurate clonal fate composition. For details, please see \ref{app:metrics}.

\textbf{COT-FM better respects known lineage knowledge.} Both real world datasets contain three time points. We first train on all time points and use the inferred dynamics to predict the latter two snapshots from the first. To assess the benefit of lineage information, we focus here on comparisons with baselines that do not use it. As shown in Table \ref{tab:real-full-all-barcode}, COT-FM achieves population \(W_2\) comparable to the best baselines, demonstrating its ability to reconstruct continuous time dynamics that connect the observed snapshots. It also outperforms these baselines on all four lineage-consistency metrics. These results demonstrate that incorporating lineage barcodes into dynamic OT modeling enables COT-FM to reconstruct more lineage-consistent dynamics while maintaining the distribution matching performance.

\textbf{COT-FM reconstructs the dynamics at unseen time point.} We also conduct hold one out experiments on the real world datasets. As shown in Table \ref{tab:real-hoo-all-barcode}, COT-FM achieves distribution matching performance comparable to or better than the best baselines, and outperforms all baselines on the lineage-consistency metrics. These results demonstrate that COT-FM can reconstruct held out intermediate snapshots and infer dynamics that better agree with lineage knowledge even at unseen time points. Other baselines are left to \ref{app:full baseline results}.

\begin{table}[ht]
  \centering
  \caption{Full time point experiments with all barcodes available.}
  \label{tab:real-full-all-barcode}
  \resizebox{\columnwidth}{!}{%
\begin{tabular}{llccccc}
\toprule
Dataset & Method & \shortstack{Population $W_2$\\($\downarrow$)} & \shortstack{Clone Energy\\($\downarrow$)} & \shortstack{Clone $W_2$\\($\downarrow$)} & \shortstack{Normalized rank\\($\uparrow$)} & \shortstack{Fate JS\\($\downarrow$)} \\
\midrule
\multirow{4}{*}{Mouse} & OT-CFM & $\mathbf{3.761\!\pm\!0.005}$ & $\underline{10.290\!\pm\!0.014}$ & $\underline{9.205\!\pm\!0.009}$ & $\underline{0.545\!\pm\!0.002}$ & $0.342\!\pm\!0.002$ \\
 & WFR-FM & $3.800\!\pm\!0.009$ & $10.299\!\pm\!0.009$ & $9.209\!\pm\!0.008$ & $0.542\!\pm\!0.001$ & $\underline{0.341\!\pm\!0.002}$ \\
 & AM & $6.188\!\pm\!0.005$ & $11.574\!\pm\!0.012$ & $9.636\!\pm\!0.008$ & $0.486\!\pm\!0.000$ & $0.379\!\pm\!0.000$ \\
 & COT-FM & $\underline{3.774\!\pm\!0.003}$ & $\mathbf{8.691\!\pm\!0.019}$ & $\mathbf{8.323\!\pm\!0.010}$ & $\mathbf{0.659\!\pm\!0.002}$ & $\mathbf{0.255\!\pm\!0.003}$ \\
\midrule
\multirow{4}{*}{CLADES} & OT-CFM & $\mathbf{2.934\!\pm\!0.035}$ & $7.672\!\pm\!0.057$ & $\underline{7.785\!\pm\!0.042}$ & $0.602\!\pm\!0.004$ & $0.327\!\pm\!0.009$ \\
 & WFR-FM & $2.956\!\pm\!0.028$ & $\underline{7.616\!\pm\!0.049}$ & $7.863\!\pm\!0.085$ & $\underline{0.603\!\pm\!0.002}$ & $\underline{0.318\!\pm\!0.009}$ \\
 & AM & $7.205\!\pm\!0.007$ & $9.659\!\pm\!0.014$ & $8.266\!\pm\!0.007$ & $0.593\!\pm\!0.001$ & $0.499\!\pm\!0.001$ \\
 & COT-FM & $\underline{2.942\!\pm\!0.042}$ & $\mathbf{6.781\!\pm\!0.099}$ & $\mathbf{7.255\!\pm\!0.049}$ & $\mathbf{0.697\!\pm\!0.004}$ & $\mathbf{0.242\!\pm\!0.009}$ \\
\bottomrule
\end{tabular}%
  }
\end{table}

\begin{table}[ht]
  \centering
  \caption{Hold one out experiments with all barcodes available.}
  \label{tab:real-hoo-all-barcode}
  \resizebox{\columnwidth}{!}{%
\begin{tabular}{llccccc}
\toprule
Dataset & Method & \shortstack{Population $W_2$\\ ($\downarrow$)} & \shortstack{Clone Energy\\($\downarrow$)} & \shortstack{Clone $W_2$\\($\downarrow$)} & \shortstack{Normalized rank\\($\uparrow$)} & \shortstack{Fate JS\\($\downarrow$)} \\
\midrule
\multirow{4}{*}{Mouse} & OT-CFM & $4.167\!\pm\!0.002$ & $9.705\!\pm\!0.013$ & $\underline{8.408\!\pm\!0.006}$ & $0.551\!\pm\!0.001$ & $0.314\!\pm\!0.001$ \\
 & WFR-FM & $\underline{4.005\!\pm\!0.009}$ & $\underline{9.673\!\pm\!0.015}$ & $8.481\!\pm\!0.009$ & $\underline{0.559\!\pm\!0.001}$ & $0.336\!\pm\!0.002$ \\
 & AM & $5.556\!\pm\!0.004$ & $10.652\!\pm\!0.004$ & $8.921\!\pm\!0.001$ & $0.525\!\pm\!0.000$ & $\underline{0.304\!\pm\!0.001}$ \\
 & COT-FM & $\mathbf{3.995\!\pm\!0.005}$ & $\mathbf{8.158\!\pm\!0.021}$ & $\mathbf{7.627\!\pm\!0.011}$ & $\mathbf{0.662\!\pm\!0.002}$ & $\mathbf{0.237\!\pm\!0.001}$ \\
\midrule
\multirow{4}{*}{CLADES} & OT-CFM & $5.341\!\pm\!0.018$ & $9.288\!\pm\!0.092$ & $7.992\!\pm\!0.037$ & $0.555\!\pm\!0.007$ & $0.447\!\pm\!0.012$ \\
 & WFR-FM & $\mathbf{5.201\!\pm\!0.012}$ & $\underline{8.736\!\pm\!0.061}$ & $\underline{7.840\!\pm\!0.027}$ & $\underline{0.561\!\pm\!0.005}$ & $\underline{0.415\!\pm\!0.010}$ \\
 & AM & $7.396\!\pm\!0.004$ & $12.537\!\pm\!0.007$ & $9.349\!\pm\!0.003$ & $0.540\!\pm\!0.000$ & $0.502\!\pm\!0.000$ \\
 & COT-FM & $\underline{5.285\!\pm\!0.013}$ & $\mathbf{7.663\!\pm\!0.055}$ & $\mathbf{7.152\!\pm\!0.029}$ & $\mathbf{0.645\!\pm\!0.003}$ & $\mathbf{0.357\!\pm\!0.007}$ \\
\bottomrule
\end{tabular}%
  }
\end{table}

\subsection{COT-FM generalizes to unseen barcodes}
\label{sec:partial barcode}
Under partial barcode supervision, we compare COT-FM with lineage-informed dynamic OT baselines in terms of dynamics reconstruction and lineage consistency. For each dataset, we randomly mask 70\% of clonal barcode identities, use the remaining 30\% as lineage supervision during training, and evaluate lineage consistency on all barcodes. This setting tests whether methods can generalize limited lineage knowledge to clones whose barcode identities are unavailable during training. We conduct both full time point and hold one out experiments. As shown in Tables \ref{tab:real-full-partial-barcode} and \ref{tab:real-hoo-partial-barcode}, COT-FM substantially outperforms the baselines on lineage-consistency metrics in both settings, demonstrating stronger generalization to unseen clonal lineages.

\begin{table}[ht]
  \centering
  \caption{Full time point experiments with partial barcode.}
  \label{tab:real-full-partial-barcode}
  \resizebox{\columnwidth}{!}{%
\begin{tabular}{llccccc}
\toprule
Dataset & Method & \shortstack{Population $W_2$\\($\downarrow$)} & \shortstack{Clone Energy\\($\downarrow$)} & \shortstack{Clone $W_2$ \\($\downarrow$)} & \shortstack{Normalized rank\\($\uparrow$)} & \shortstack{Fate JS\\($\downarrow$)} \\
\midrule
\multirow{5}{*}{Mouse} & L-OT-CFM & $\underline{3.801\!\pm\!0.006}$ & $10.273\!\pm\!0.010$ & $9.225\!\pm\!0.007$ & $0.542\!\pm\!0.002$ & $\underline{0.341\!\pm\!0.002}$ \\
 & sOT & $\mathbf{3.761\!\pm\!0.004}$ & $10.284\!\pm\!0.015$ & $\underline{9.203\!\pm\!0.010}$ & $\underline{0.545\!\pm\!0.002}$ & $0.342\!\pm\!0.002$ \\
 & Moslin-FM & $3.808\!\pm\!0.005$ & $\underline{10.257\!\pm\!0.008}$ & $9.231\!\pm\!0.009$ & $0.541\!\pm\!0.001$ & $0.343\!\pm\!0.001$ \\
 & LOTUS & $6.354\!\pm\!3.044$ & $11.007\!\pm\!2.697$ & $9.740\!\pm\!2.239$ & $\underline{0.545\!\pm\!0.044}$ & $0.344\!\pm\!0.044$ \\
 & COT-FM & $3.809\!\pm\!0.005$ & $\mathbf{8.534\!\pm\!0.063}$ & $\mathbf{8.274\!\pm\!0.034}$ & $\mathbf{0.665\!\pm\!0.005}$ & $\mathbf{0.250\!\pm\!0.008}$ \\
\midrule
\multirow{5}{*}{CLADES} & L-OT-CFM & $2.970\!\pm\!0.038$ & $7.471\!\pm\!0.086$ & $\underline{7.750\!\pm\!0.075}$ & $0.616\!\pm\!0.008$ & $0.319\!\pm\!0.006$ \\
 & sOT & $\mathbf{2.929\!\pm\!0.032}$ & $7.692\!\pm\!0.054$ & $7.806\!\pm\!0.059$ & $0.601\!\pm\!0.004$ & $0.329\!\pm\!0.006$ \\
 & Moslin-FM & $3.021\!\pm\!0.029$ & $\underline{7.410\!\pm\!0.099}$ & $7.803\!\pm\!0.075$ & $0.616\!\pm\!0.007$ & $\underline{0.301\!\pm\!0.006}$ \\
 & LOTUS & $7.822\!\pm\!0.886$ & $10.219\!\pm\!2.625$ & $9.367\!\pm\!1.645$ & $\underline{0.649\!\pm\!0.086}$ & $0.327\!\pm\!0.081$ \\
 & COT-FM & $\underline{2.935\!\pm\!0.035}$ & $\mathbf{6.779\!\pm\!0.123}$ & $\mathbf{7.288\!\pm\!0.074}$ & $\mathbf{0.692\!\pm\!0.013}$ & $\mathbf{0.247\!\pm\!0.014}$ \\
\bottomrule
\end{tabular}%
  }
\end{table}

\begin{table}[ht]
  \centering
  \caption{Hold one out experiments with partial barcode.}
  \label{tab:real-hoo-partial-barcode}
  \resizebox{\columnwidth}{!}{%
\begin{tabular}{llccccc}
\toprule
Dataset & Method & \shortstack{Population $W_2$\\($\downarrow$)} & \shortstack{Clone Energy\\($\downarrow$)} & \shortstack{Clone $W_2$\\($\downarrow$)} & \shortstack{Normalized rank\\($\uparrow$)} & \shortstack{Fate JS\\($\downarrow$)} \\
\midrule
\multirow{5}{*}{Mouse} & L-OT-CFM & $\underline{4.148\!\pm\!0.005}$ & $9.586\!\pm\!0.013$ & $8.321\!\pm\!0.007$ & $0.550\!\pm\!0.001$ & $\underline{0.305\!\pm\!0.001}$ \\
 & sOT & $4.168\!\pm\!0.002$ & $9.704\!\pm\!0.013$ & $8.407\!\pm\!0.007$ & $\underline{0.551\!\pm\!0.001}$ & $0.314\!\pm\!0.001$ \\
 & Moslin-FM & $\underline{4.148\!\pm\!0.005}$ & $\underline{9.550\!\pm\!0.020}$ & $\underline{8.301\!\pm\!0.012}$ & $0.548\!\pm\!0.001$ & $\underline{0.305\!\pm\!0.002}$ \\
 & LOTUS & $8.568\!\pm\!2.982$ & $11.255\!\pm\!3.658$ & $10.448\!\pm\!5.024$ & $0.512\!\pm\!0.018$ & $0.336\!\pm\!0.019$ \\
 & COT-FM & $\mathbf{3.988\!\pm\!0.003}$ & $\mathbf{8.066\!\pm\!0.027}$ & $\mathbf{7.564\!\pm\!0.012}$ & $\mathbf{0.662\!\pm\!0.003}$ & $\mathbf{0.235\!\pm\!0.002}$ \\
\midrule
\multirow{5}{*}{CLADES} & L-OT-CFM & $\underline{5.326\!\pm\!0.033}$ & $\underline{9.064\!\pm\!0.102}$ & $\underline{7.876\!\pm\!0.046}$ & $\underline{0.561\!\pm\!0.007}$ & $0.439\!\pm\!0.016$ \\
 & sOT & $5.340\!\pm\!0.020$ & $9.291\!\pm\!0.076$ & $7.994\!\pm\!0.034$ & $0.557\!\pm\!0.005$ & $0.445\!\pm\!0.008$ \\
 & Moslin-FM & $5.335\!\pm\!0.033$ & $9.096\!\pm\!0.063$ & $7.880\!\pm\!0.036$ & $0.558\!\pm\!0.004$ & $0.449\!\pm\!0.013$ \\
 & LOTUS & $8.730\!\pm\!3.770$ & $12.699\!\pm\!4.617$ & $9.594\!\pm\!2.175$ & $0.539\!\pm\!0.084$ & $\underline{0.435\!\pm\!0.143}$ \\
 & COT-FM & $\mathbf{5.221\!\pm\!0.027}$ & $\mathbf{7.996\!\pm\!0.273}$ & $\mathbf{7.266\!\pm\!0.141}$ & $\mathbf{0.616\!\pm\!0.021}$ & $\mathbf{0.380\!\pm\!0.030}$ \\
\bottomrule
\end{tabular}%
  }
\end{table}

L-OT-CFM and Moslin incorporate lineage information by modifying transport formulation according to barcode agreement. sOT prohibits transport between cells with known distinct barcodes. These existing approaches encode lineage information through transport costs, coupling constraints, or supervision losses, but do not explicitly model a mechanism for generalizing lineage barcode information to cells without available barcode. In contrast, COT-FM encodes lineage information through a deformation field defined over the entire state space. This explicitly extends guidance learned from barcode-labeled cells to nearby cells whose barcode identities may be unavailable, supporting generalization from limited lineage supervision.

These results establish COT-FM as a powerful tool for reconstructing continuous time dynamics from partially paired snapshots. With sparse temporal observations and limited lineage barcode information, COT-FM reconstructs lineage-consistent dynamics and more effectively generalizes lineage knowledge to cells from unseen clonal lineages. We also test COT-FM on different barcode visibility in \ref{app:barcode_visibility}.
\section{Conclusion}
\label{sec:conclusion}
COT-FM provides a principled variational framework for incorporating partial correspondence knowledge into continuous time population dynamics. Lineage tracing provides a concrete and important source of such knowledge. By incorporating prior lineage knowledge into dynamics inference, COT-FM reconstructs more lineage-consistent dynamics while maintaining population-level distribution matching. Empirically, the shared deformation field also supports generalization to unobserved time points and unseen clonal lineages.

A key mathematical contribution is the dynamic formulation of COT and its equivalence with static COT, providing a principled way to incorporate prior correspondence knowledge into dynamic OT. This bridges the current gap between knowledge-informed static OT and dynamic OT-based dynamics inference frameworks. However, the current framework does not yet accommodate unbalanced marginals, stochastic dynamics, or more complex OT variants such as Gromov-Wasserstein. Extending COT-FM to these broader formulations will be an interesting direction for future work.

\section*{Impact Statements}
This paper presents work whose goal is to advance the field of machine learning. There are many potential societal consequences of our work, none of which we feel must be specifically highlighted here.

\section*{AI use disclosure}
The authors proposed the scientific problem, the idea, developed the theory and designed the algorithm. The codes were wrote with the assistance of AI. We wrote the manuscript and used generative AI tools to assist with translation and language polishing. We did not use generative AI tools to generate scientific ideas, develop the theoretical framework, or write the scientific content of the paper. All AI-assisted content, including translations and codes, were independently checked by the authors, and all final scientific and editorial decisions were made by the authors. We take full responsibility for the final content of this work.

\section*{Author Contribution}
J.Y. and M.H. developed the mathematical framework. M.H. wrote the theory part and proofs. Z.Z. designed the algorithm and the experimental settings. Z.Z., M.H and S.S. implemented the algorithm and run the experiments. J.Y., Z.Z., S.S., and M.H. contributed equally to this work. L.Z. and P.Z. supervised the research. 

\bibliography{example_paper}
\bibliographystyle{icml2027}

\newpage
\appendix
\onecolumn

\section{Proofs}
\label{sec:proofs}
\noindent\textbf{Regularity assumptions.}
We work on $\mathcal X=\mathbb R^d$ and fix $\alpha\in[0,1]$. For any $\rho_0,\rho_1\in\mathcal P_2(\mathcal X)$, let $\mathcal A(\rho_0,\rho_1)$ consist of pairs $(\rho_t,v_t)$ with the prescribed endpoints, $\rho\in AC^2([0,1];\mathcal P_2(\mathcal X))$, and $v\in L^2(dt\,d\rho_t;\mathbb R^d)$ satisfying the continuity equation $\partial_t\rho_t+\nabla\cdot(\rho_t v_t)=0$ in the distributional sense.

For regularity, we assume $\mu_0,\mu_1\in\mathcal P_2(\mathcal X)$. For each $u\in\mathcal U_{\mathrm{inv}} \subset C^1(\mathcal X;\mathbb R^d)$, we assume that $\Phi_t^u(x)=x+(1-t)\alpha u(x)$ is a global $C^1$-diffeomorphism for every $t\in[0,1]$ and that, with $M_t(x)=D_x\Phi_t^u(x)$,
\[
L = \sup_{t\in[0,1],\,x\in\mathcal X}
\max\bigl\{\|M_t(x)\|,\|M_t(x)^{-1}\|\bigr\}
<\infty.
\]
This bound may depend on $u$. For Proposition~4.3, we additionally assume that the static COT infimum is attained.

\subsection{Proof of Theorem~\ref{thm:pullback-path}}
\label{app:pullback}

\noindent\textbf{Theorem~\ref{thm:pullback-path}
(Pullback conditional path and velocity).}

\begingroup\itshape
Let $u\in C^1(\mathbb R^d;\mathbb R^d)$ and suppose that $\Phi_t^u$ is a $C^1$ diffeomorphism of $\mathbb R^d$ for every $t\in[0,1]$. The pullback path \eqref{eq:pullback-path} connects $x_0$ to $x_1$. Writing the space Jacobian
\begin{equation}
M_t(x):=D\Phi_t^u(x)=I+\alpha(1-t)Du(x),
\end{equation}
the corresponding conditional velocity is
\begin{equation}
v_t(x_t|x_0,x_1)=M_t(x_t)^{-1}
\left[x_1-T_u^\alpha(x_0)+\alpha u(x_t)\right].
\end{equation}
\par\endgroup

\begin{proof}
By the definitions of $\Phi_t^u$ and $z_t$,
\[
\begin{aligned}
    \Phi_t^u(x)&=x+\alpha(1-t)u(x),
    &\partial_t\Phi_t^u(x)&=-\alpha u(x),\\
    z_t&=(1-t)T_u^\alpha(x_0)+tx_1,
    &\dot{z}_t&=x_1-T_u^\alpha(x_0).
\end{aligned}
\]
Since $\Phi_0^u=T_u^\alpha$ and $\Phi_1^u=\mathrm{Id}$, the pullback path satisfies
\[
    x_{t=0}=(\Phi_0^u)^{-1}(z_0)=x_0,
    \qquad
    x_{t=1}=(\Phi_1^u)^{-1}(z_1)=x_1.
\]
Differentiating $z_t=\Phi_t^u(x_t)$ with respect to $t$ gives
\[
    \dot{z}_t=-\alpha u(x_t)+M_t(x_t)\dot{x}_t.
\]
Substituting $\dot{z}_t=x_1-T_u^\alpha(x_0)$ and rearranging yields
\[
    \dot{x}_t=M_t(x_t)^{-1}
    \left[x_1-T_u^\alpha(x_0)+\alpha u(x_t)\right].
\]
This completes the proof.
\end{proof}

\subsection{Proof of Theorem~\ref{thm:static-dynamic}}
\label{app:equivalence}

\noindent\textbf{Theorem~\ref{thm:static-dynamic}
(Static--dynamic equivalence).}

\begingroup\itshape
Let the static COT objective $\mathcal F$ be defined in Eq.~\eqref{eq:cot-objective} and the dynamic COT objective $\mathcal G$ as above. Suppose that, for every $u\in\mathcal U_{\mathrm{inv}}$, the map $\Phi_t^u$ and its inverse satisfy the required invertibility and regularity conditions. Then
\begin{equation}
\inf_{\substack{\pi\in\Pi(\mu_0,\mu_1)\\u\in\mathcal U_{\mathrm{inv}}}}
\mathcal F(\pi,u)
=
\inf_{\substack{u\in\mathcal U_{\mathrm{inv}}\\(\mu_t,v_t)\in\mathcal A(\mu_0,\mu_1)}}
\mathcal G(u,\mu_t,v_t).
\end{equation}
\par\endgroup

\begin{proof}
For convenience, collect the terms depending only on $u$ into
\[
R(u):=\alpha(1-\alpha)
\int_{\mathcal X}\|u(x)\|^2\,d\mu_0(x)
+\operatorname{Reg}(u)+\mathcal L_{\mathrm{lm}}(u).
\]
Fix $u\in\mathcal U_{\mathrm{inv}}$ and write
$\Psi_t=(\Phi_t^u)^{-1}$.
Under the standing assumptions, both $\Phi_t^u$ and $\Psi_t$
are uniformly $L$-Lipschitz in space.
Since $\alpha u(x)=\Phi_0^u(x)-x$, we have
\[
\|\alpha u(x)\|
\leq \|\Phi_0^u(0)\|+(L+1)\|x\|.
\]
In particular, $(T_u^\alpha)_{\#}\mu_0
\in\mathcal P_2(\mathcal X)$.

Expanding the quadratic terms gives
\[
\begin{aligned}
&(1-\alpha)\|x-y\|^2+\alpha\|x+u(x)-y\|^2\\
&\qquad=\|T_u^\alpha(x)-y\|^2+\alpha(1-\alpha)\|u(x)\|^2.
\end{aligned}
\]
Since $\mu_0$ is the first marginal of $\pi$, the static objective
can be written as
\[
\mathcal F(\pi,u)
=\int_{\mathcal X\times\mathcal X}
\|T_u^\alpha(x)-y\|^2\,d\pi(x,y)+R(u).
\]

Set $\gamma=(T_u^\alpha,\mathrm{Id})_{\#}\pi$.
Its marginals are $(T_u^\alpha)_{\#}\mu_0$ and $\mu_1$, and
\[
\begin{aligned}
&\int_{\mathcal X\times\mathcal X}
\|T_u^\alpha(x)-y\|^2\,d\pi(x,y)
=\int_{\mathcal X\times\mathcal X}
\|z-y\|^2\,d\gamma(z,y).
\end{aligned}
\]
Because $T_u^\alpha=\Phi_0^u$ is invertible,
this pushforward is a bijection between the two coupling sets,
with inverse
$\gamma\mapsto ((T_u^\alpha)^{-1},\mathrm{Id})_{\#}\gamma$.
Thus,
\[
\inf_{\pi\in\Pi(\mu_0,\mu_1)}\mathcal F(\pi,u)
=W_2^2\bigl((T_u^\alpha)_{\#}\mu_0,\mu_1\bigr)+R(u).
\]

Next, let $(\mu_t,v_t)\in\mathcal A(\mu_0,\mu_1)$.
Under the coordinate transformation $z=\Phi_t^u(x)$,
set $\nu_t=(\Phi_t^u)_{\#}\mu_t$
and define
\[
w_t\bigl(\Phi_t^u(x)\bigr)
=\partial_t\Phi_t^u(x)+D\Phi_t^u(x)v_t(x).
\]
Since $\Phi_0^u=T_u^\alpha$ and $\Phi_1^u=\mathrm{Id}$,
the transformed endpoints are
\[
\nu_0=(T_u^\alpha)_{\#}\mu_0,\qquad \nu_1=\mu_1.
\]
Moreover, $\partial_t\Phi_t^u(x)=-\alpha u(x)$ and
$D\Phi_t^u(x)=M_t(x)$, so
\[
w_t\bigl(\Phi_t^u(x)\bigr)
=M_t(x)v_t(x)-\alpha u(x).
\]

Since $\mu\in AC^2([0,1];\mathcal P_2(\mathcal X))$,
its second moments are uniformly bounded in time.
Together with the linear growth estimate above, this implies
\[
\begin{aligned}
K^2
&:=\sup_{t\in[0,1]}
\int_{\mathcal X}\|\alpha u(x)\|^2\,d\mu_t(x)\\
&\leq C_u\left(
1+\sup_{t\in[0,1]}
\int_{\mathcal X}\|x\|^2\,d\mu_t(x)
\right)<\infty
\end{aligned}
\]
for some constant $C_u>0$.
By the triangle inequality and the uniform Lipschitz
continuity of $\Phi_t^u$, we obtain
\[
\begin{aligned}
W_2(\nu_t,\nu_s)
&\leq W_2\bigl((\Phi_t^u)_{\#}\mu_t,
                (\Phi_t^u)_{\#}\mu_s\bigr)\\
&\quad+W_2\bigl((\Phi_t^u)_{\#}\mu_s,
                (\Phi_s^u)_{\#}\mu_s\bigr)\\
&\leq L W_2(\mu_t,\mu_s)
+\left(
\int_{\mathcal X}
\|\Phi_t^u(x)-\Phi_s^u(x)\|^2\,d\mu_s(x)
\right)^{1/2}\\
&\leq L W_2(\mu_t,\mu_s)+K|t-s|.
\end{aligned}
\]
Hence $\nu\in AC^2([0,1];\mathcal P_2(\mathcal X))$.
Furthermore,
\[
\begin{aligned}
&\int_0^1\!\int_{\mathcal X}
\|w_t(z)\|^2\,d\nu_t(z)\,dt\\
&=\int_0^1\!\int_{\mathcal X}
\|M_t(x)v_t(x)-\alpha u(x)\|^2\,d\mu_t(x)\,dt\\
&\leq 2L^2\int_0^1\!\int_{\mathcal X}
\|v_t(x)\|^2\,d\mu_t(x)\,dt+2K^2<\infty.
\end{aligned}
\]
Thus $w\in L^2(dt\,d\nu_t;\mathbb R^d)$. By the definition of $L_u$ and a change of variables,
\[
\begin{aligned}
&\int_0^1\int_{\mathcal X}
L_u\bigl(t,x,v_t(x)\bigr)\,d\mu_t(x)\,dt
=\int_0^1\int_{\mathcal X}
\|w_t(z)\|^2\,d\nu_t(z)\,dt.
\end{aligned}
\]

We now verify the continuity equation for $(\nu_t,w_t)$.
For $\varphi\in C_c^1((0,1)\times\mathcal X)$, set
$\psi(t,x)=\varphi(t,\Phi_t^u(x))$.
Since $(t,z)\mapsto(t,(\Phi_t^u)^{-1}(z))$ is continuous,
$\psi$ has compact support. Testing the continuity equation
for $(\mu_t,v_t)$ with $\psi$ and applying the chain rule gives
\[
\begin{aligned}
0
&=\int_0^1\!\int_{\mathcal X}
\bigl(\partial_t\psi(t,x)
+\nabla_x\psi(t,x)\cdot v_t(x)\bigr)\,d\mu_t(x)\,dt\\
&=\int_0^1\!\int_{\mathcal X}
\bigl(\partial_t\varphi(t,\Phi_t^u(x))
+\nabla_z\varphi(t,\Phi_t^u(x))
\cdot w_t(\Phi_t^u(x))\bigr)\,d\mu_t(x)\,dt\\
&=\int_0^1\!\int_{\mathcal X}
\bigl(\partial_t\varphi(t,z)
+\nabla_z\varphi(t,z)\cdot w_t(z)\bigr)\,d\nu_t(z)\,dt.
\end{aligned}
\]
Thus the transformed measure and velocity satisfy, in the
distributional sense,
\[
\partial_t\nu_t+\nabla_z\cdot(\nu_t w_t)=0.
\]

Conversely, let
$(\nu_t,w_t)\in
\mathcal A((T_u^\alpha)_{\#}\mu_0,\mu_1)$
and set $\mu_t=(\Psi_t)_{\#}\nu_t$.
Since
\[
\|\Psi_t(z)\|
\leq L\|z-\Phi_t^u(0)\|,
\]
the uniform second moment bound for $\nu_t$
carries over to $\mu_t$.
Differentiating $\Phi_t^u(\Psi_t(z))=z$ yields
\[
\partial_t\Psi_t(z)
=M_t(\Psi_t(z))^{-1}\alpha u(\Psi_t(z)).
\]
Consequently, the uniform bound on $M_t^{-1}$
and the linear growth estimate imply
\[
\|\partial_t\Psi_t(z)\|
\leq C_u(1+\|z\|).
\]
Applying the preceding estimates to $\Psi_t$ yields
$\mu\in AC^2([0,1];\mathcal P_2(\mathcal X))$ and
$v\in L^2(dt\,d\mu_t;\mathbb R^d)$, where
\[
v_t(x)=M_t(x)^{-1}
\left[w_t\bigl(\Phi_t^u(x)\bigr)+\alpha u(x)\right].
\]
The same test function argument establishes the continuity
equation for $(\mu_t,v_t)$. We have therefore established a bijection between
$\mathcal A(\mu_0,\mu_1)$ and
$\mathcal A((T_u^\alpha)_{\#}\mu_0,\mu_1)$
that preserves the corresponding transport costs.
By the Benamou--Brenier formula,
\[
\inf_{(\mu_t,v_t)\in\mathcal A(\mu_0,\mu_1)}
\mathcal G(u,\mu_t,v_t)
=W_2^2\bigl((T_u^\alpha)_{\#}\mu_0,\mu_1\bigr)+R(u).
\]
The static and dynamic infima are thus equal for each fixed
$u\in\mathcal U_{\mathrm{inv}}$.
Taking the infimum over $u$ on both sides completes the proof.
\end{proof}

\subsection{Proof of Proposition~\ref{prop:optimal-dynamic-construction}}
\label{app:marginal velocity}

\noindent\textbf{Proposition~\ref{prop:optimal-dynamic-construction}
(Construction of an optimal dynamic solution).}

\begingroup\itshape
Suppose that $(\pi^*,u^*)$ is an optimal solution of the static COT problem over $\mathcal U_{\mathrm{inv}}$. For an endpoint pair $(x_0,x_1)\sim\pi^*$, let $x_t$ be the pullback conditional path constructed in Section~\ref{sec:pullback-path} using $u^*$. Define the corresponding marginal distribution and velocity field by
\begin{equation}
    \mu_t=\operatorname{Law}(x_t),
    \quad
    v_t(x)=\mathbb{E}_{\pi^*}
    \left[v_t(x_t|x_0,x_1)|x_t=x\right].
\end{equation}
Under suitable conditions, $(u^*,\mu_t,v_t)$ is an optimal solution of the dynamic COT problem, and
\begin{equation}
    \mathcal{G}(u^*,\mu_t,v_t)
    =
    \mathcal{F}(\pi^*,u^*).
\end{equation}
\par\endgroup

\begin{proof}
We work under the assumptions of Theorem~\ref{thm:static-dynamic}
and assume that the constructed measure path and velocity
field satisfy the required regularity and integrability conditions.
For $(x_0,x_1)\sim\pi^*$, let
\[
z_0=T_{u^*}^{\alpha}(x_0),\qquad z_1=x_1,
\]
and denote the coupling of $(z_0,z_1)$ by $\gamma^*$. Its marginals
are $(T_{u^*}^{\alpha})_{\#}\mu_0$ and $\mu_1$.

Recall from the proof of Theorem~\ref{thm:static-dynamic} that,
for fixed $u$, the static objective has the completed-square form
\[
\mathcal F(\pi,u)
=\mathbb E_{\pi}\!\left[
\|T_u^{\alpha}(x_0)-x_1\|^2
\right]+R(u),
\]
where $R(u)$ collects the terms depending only on $u$.
Since $(\pi^*,u^*)$ is a static optimum, $\pi^*$ minimizes the
first term for the fixed field $u^*$. The invertible change of
variables in the proof of Theorem~\ref{thm:static-dynamic} therefore
shows that $\gamma^*$ is an optimal coupling for the squared-distance
cost between the transformed endpoint measures.
In particular,
\[
\begin{aligned}
W_2^2\bigl((T_{u^*}^{\alpha})_{\#}\mu_0,\mu_1\bigr)
&=\mathbb E_{\gamma^*}\!\left[\|z_1-z_0\|^2\right]\\
&=\mathbb E_{\pi^*}\!\left[
\|x_1-T_{u^*}^{\alpha}(x_0)\|^2
\right].
\end{aligned}
\]

For $(z_0,z_1)\sim\gamma^*$, consider the linear path
\[
z_t=(1-t)z_0+tz_1,\qquad \dot z_t=z_1-z_0.
\]
Let $\nu_t$ be its marginal measure and define its
marginal velocity field by
\[
w_t(z)=\mathbb E_{\gamma^*}\!\left[
\dot z_t\mid z_t=z
\right].
\]
For each $t\in[0,1]$, Jensen's inequality gives
\[
\begin{aligned}
\int_{\mathcal X}\|w_t(z)\|^2\,d\nu_t(z)
&=\mathbb E_{\gamma^*}\!\left[
\left\|\mathbb E_{\gamma^*}[\dot z_t\mid z_t]\right\|^2
\right]\\
&\leq\mathbb E_{\gamma^*}\!\left[\|\dot z_t\|^2\right].
\end{aligned}
\]
Since $\dot z_t=z_1-z_0$ and $\gamma^*$ is an optimal coupling,
integrating over $t\in[0,1]$ yields
\[
\begin{aligned}
\int_0^1\!\int_{\mathcal X}
\|w_t(z)\|^2\,d\nu_t(z)\,dt
&\leq\mathbb E_{\gamma^*}\!\left[\|z_1-z_0\|^2\right]\\
&=W_2^2\bigl((T_{u^*}^{\alpha})_{\#}\mu_0,\mu_1\bigr).
\end{aligned}
\]
On the other hand, the marginal measure $\nu_t$ and
velocity $w_t$ satisfy the continuity equation and connect
$(T_{u^*}^{\alpha})_{\#}\mu_0$ to $\mu_1$.
Thus, by the Benamou--Brenier formula, their kinetic cost is
at least the dynamic OT optimum:
\[
\int_0^1\!\int_{\mathcal X}
\|w_t(z)\|^2\,d\nu_t(z)\,dt
\geq W_2^2\bigl((T_{u^*}^{\alpha})_{\#}\mu_0,\mu_1\bigr).
\]
Combining the two inequalities gives
\[
\int_0^1\!\int_{\mathcal X}
\|w_t(z)\|^2\,d\nu_t(z)\,dt
=W_2^2\bigl((T_{u^*}^{\alpha})_{\#}\mu_0,\mu_1\bigr).
\]

By Theorem~\ref{thm:pullback-path},
$x_t=(\Phi_t^{u^*})^{-1}(z_t)$ connects $x_0$ to $x_1$.
Consequently, its marginal measure path satisfies
$\mu_{t=0}=\mu_0$ and $\mu_{t=1}=\mu_1$.
Since $v_t(x)=\mathbb E_{\pi^*}[\dot x_t\mid x_t=x]$,
the marginal measure and velocity satisfy
\[
\partial_t\mu_t+\nabla\cdot(\mu_t v_t)=0.
\]
Thus $(\mu_t,v_t)\in\mathcal A(\mu_0,\mu_1)$ under the stated
regularity assumptions.

It remains to relate the two marginal velocity fields.
Writing $M_t(x)=D\Phi_t^{u^*}(x)$,
Theorem~\ref{thm:pullback-path} gives
\[
\dot z_t=M_t(x_t)\dot x_t-\alpha u^*(x_t).
\]
Since $z_t=\Phi_t^{u^*}(x_t)$ and $\Phi_t^{u^*}$ is invertible,
conditioning on $z_t$ is equivalent to conditioning on $x_t$.
Taking conditional expectations therefore yields
\[
w_t\bigl(\Phi_t^{u^*}(x)\bigr)
=M_t(x)v_t(x)-\alpha u^*(x).
\]
The coordinate transformation and cost identity established
in the proof of Theorem~\ref{thm:static-dynamic} now give
\[
\begin{aligned}
&\int_0^1\!\int_{\mathcal X}
L_{u^*}\bigl(t,x,v_t(x)\bigr)\,d\mu_t(x)\,dt\\
&\qquad=\int_0^1\!\int_{\mathcal X}
\|w_t(z)\|^2\,d\nu_t(z)\,dt\\
&\qquad=W_2^2\bigl((T_{u^*}^{\alpha})_{\#}\mu_0,\mu_1\bigr).
\end{aligned}
\]
Adding $R(u^*)$ to both sides and using the completed-square
form of the static objective gives
\[
\mathcal G(u^*,\mu_t,v_t)
=W_2^2\bigl((T_{u^*}^{\alpha})_{\#}\mu_0,\mu_1\bigr)+R(u^*)
=\mathcal F(\pi^*,u^*).
\]
Finally, $(\pi^*,u^*)$ is a static optimum, and
Theorem~\ref{thm:static-dynamic} states that the static and
dynamic optimal values coincide. Hence the admissible triple
$(u^*,\mu_t,v_t)$ attains the dynamic optimum.
\end{proof}

\subsection{Proof of Theorem~\ref{thm:jvp-cfm}}
\label{app:jvp}

\noindent\textbf{Theorem~\ref{thm:jvp-cfm}
(Optimal velocity of CFM and JVP).}

\begingroup\itshape
For a given deformation field $u$ and coupling $\pi$, under sufficient regularity conditions, the CFM and JVP objectives have the same optimal velocity field.
\par\endgroup

\begin{proof}
Fix $u$ and $\pi$. Let $t\sim\mathcal U[0,1]$ and $(x_0,x_1)\sim\pi$, and let $x_t$ and $\dot x_t$ be the corresponding pullback conditional path and velocity. Assume that $\dot x_t$ is square-integrable and that $M_t(x_t)$ and its inverse are bounded. We compare the objectives over square-integrable velocity fields. The resulting optimal fields are understood $dt\,d\mu_t$-almost everywhere.

Define the marginal velocity field
\[
v_t(x)=\mathbb E\!\left[\dot x_t\mid x_t=x\right],
\]
where $t$ is fixed in the conditional expectation. By its definition,
\[
\mathbb E\!\left[\dot x_t-v_t(x_t)\mid t,x_t\right]=0.
\]
The CFM objective is
\[
\mathcal L_{\mathrm{CFM}}(\theta)
=\mathbb E\!\left[\|v_\theta(t,x_t)-\dot x_t\|^2\right].
\]
Adding and subtracting $v_t(x_t)$ and expanding the square, the cross term has zero expectation. Thus,
\[
\begin{aligned}
\mathcal L_{\mathrm{CFM}}(\theta)
={}&\mathbb E\!\left[\|v_\theta(t,x_t)-v_t(x_t)\|^2\right]\\
&+\mathbb E\!\left[\|v_t(x_t)-\dot x_t\|^2\right].
\end{aligned}
\]
The second term does not depend on $v_\theta$, while the first is nonnegative. Therefore, the optimal CFM velocity field is $v_t(x)$.

By the conditional velocity in Theorem~\ref{thm:pullback-path},
\[
M_t(x_t)\dot x_t
=x_1-T_u^\alpha(x_0)+\alpha u(x_t).
\]
The JVP objective can therefore be written as
\[
\mathcal L_{\mathrm{JVP}}(\theta)
=\mathbb E\!\left[
\left\|M_t(x_t)\bigl(v_\theta(t,x_t)-\dot x_t\bigr)\right\|^2
\right].
\]
Again, add and subtract $v_t(x_t)$. Since $M_t(x_t)$ is determined by $t$ and $x_t$, the cross term has zero expectation by the conditional expectation above. Hence,
\[
\begin{aligned}
\mathcal L_{\mathrm{JVP}}(\theta)
={}&\mathbb E\!\left[
\left\|M_t(x_t)\bigl(v_\theta(t,x_t)-v_t(x_t)\bigr)\right\|^2
\right]\\
&+\mathbb E\!\left[
\left\|M_t(x_t)\bigl(v_t(x_t)-\dot x_t\bigr)\right\|^2
\right].
\end{aligned}
\]
The second term does not depend on $v_\theta$. Since $M_t(x_t)$ is invertible, the nonnegative first term vanishes precisely when $v_\theta(t,x_t)=v_t(x_t)$. Thus, the JVP objective has the same optimal velocity field as CFM:
\[
v_t(x)=\mathbb E\!\left[\dot x_t\mid x_t=x\right].
\]
This establishes the result for optimization over velocity fields. When $(\pi,u)=(\pi^*,u^*)$ as in Proposition~\ref{prop:optimal-dynamic-construction}, the common optimal field is the velocity field of the constructed dynamic COT solution.
\end{proof}

\subsection{Proof of Proposition~\ref{prop:fixed-point-iteration}}
\label{app:fixed-point-iteration}

\noindent\textbf{Proposition~\ref{prop:fixed-point-iteration}.}

\begingroup\itshape
Let \(x_t^\star\) be the true solution \(\Phi_t^{u_\phi}(x_t^\star)=z_t\), the fixed point iteration linearly converges.
\begin{equation}
\Vert x_t^{(s+1)}-x_t^\star\Vert\le\kappa(1-t)\Vert x_t^{(s)}-x_t^\star\Vert
\end{equation}
The error can be estimated through the residual.
\begin{equation}
\Vert x-x_t^\star\Vert\le\frac{\Vert \Phi_t^{u_\phi}(x)-z_t\Vert}{m_A(1-\kappa(1-t))}
\end{equation}
\par\endgroup

\begin{proof}
By definition, we have
\begin{equation}
x_t^{(s+1)}=B_t^{-1}\Big(z_t-(1-t)(g_\phi(x_t^{(s)})+b)\Big) \qquad x_t^\star=B_t^{-1}\Big(z_t-(1-t)(g_\phi(x_t^\star)+b)\Big).
\end{equation}
Subtract the two equations, we have
\begin{equation}
x_t^{(s+1)}-x_t^\star=-(1-t)B_t^{-1}\Big(g_\phi(x_t^{(s)})-g_\phi(x_t^\star)\Big).
\end{equation}
Since \(\sigma_{min}(B_t)\ge m_A, \text{Lip}(g_\phi)\le\kappa m_A\), we have
\begin{equation}
\Vert x_t^{(s+1)}-x_t^\star\Vert\le(1-t)\sigma_{min}(B_t)^{-1}\text{Lip}(g_\phi)\Vert x_t^{(s)}-x_t^\star\Vert\le\kappa(1-t)\Vert x_t^{(s)}-x_t^\star\Vert.
\end{equation}
This proves the linear convergence rate. For the error estimation via residual, consider
\begin{equation}
\Phi_t^{u_\phi}(x)-z_t = \Phi_t^{u_\phi}(x)-\Phi_t^{u_\phi}(x_t^\star)=B_t(x-x_t^\star)+(1-t)\Big(g_\phi(x)-g_\phi(x_t^\star)\Big).
\end{equation}
By direct calculation, we have
\begin{equation}
\Vert\Phi_t^{u_\phi}(x)-z_t\Vert \ge \sigma_{min}(B_t)\Vert x-x_t^\star\Vert-(1-t)\text{Lip}(g_\phi)\Vert x-x_t^\star\Vert\ge m_A(1-\kappa(1-t))\Vert x-x_t^\star\Vert. 
\end{equation}
This proves
\begin{equation}
\Vert x-x_t^\star\Vert\le\frac{\Vert \Phi_t^{u_\phi}(x)-z_t\Vert}{m_A(1-\kappa(1-t))}.
\end{equation}
\end{proof}
\section{Implementation details}
\label{sec:implementation details}

\subsection{Computational resources}
All experiments were run on personal computer with RTX 4090 GPU. 

\subsection{Network architecture}
All velocity, growth, score networks used are 5-layer neural networks with 256 neurons in each layer and SiLU \citep{elfwing2017sigmoidweightedlinearunitsneural} activations. For the deformation field of COT, we used a 2-layer neural network with 48 neurons in each layer and tanh activations. For all neural network optimization, we used Adam \citep{adam} as optimizer.

\subsection{Invertible deformation neural network}
\label{app:invertible}
\paragraph{Spectral norm projection.} Given a matrix \(W\), we first compute its singular value decomposition (SVD) \(W=U\Sigma V^{\mathrm{T}}\) where the diagonal of \(\Sigma\) are singular values \(\sigma_1\ge\sigma_2\ge\cdots\ge\sigma_r\ge0\). To make the 2-norm of \(W\) no larger than \(1\), we clip the singular values \(\tilde{\sigma}_i=\min\{\sigma_i,1\}\). The projected matrix is \(\tilde{W}=U\tilde{\Sigma}V^{\mathrm{T}}\). We have \(\Vert\tilde{W}\Vert\le1\).

\paragraph{The Lipschitz constant of \(g_\phi\).} Recall the parameterization of \(g_\phi\)
\begin{equation}
g_\phi(x)=\kappa m_A\times\text{NN}_\phi(x)
\end{equation}
where all matrices of \(\text{NN}_\phi\) has 2-norm no larger than \(1\), and \(tanh\) activations are used. Since \(\text{Lip}(tanh)=1\), the Lipschitz constant of each layer is no larger than \(1\), therefore \(\text{Lip}(\text{NN}_\phi)\le1\). Hence, \(\text{Lip}(g_\phi)\le\kappa m_A\).

\paragraph{The invertibility.} Recall the parameterization of \(\Phi_t^{u_\phi}\)
\begin{equation}
\Phi_t^{u_\phi}(x)=tx+(1-t)(Ax+b)+(1-t)g_\phi(x)=B_tx+(1-t)g_\phi(x)+(1-t)b.
\end{equation}
We have
\begin{equation}
\Phi_t^{u_\phi}(x)-\Phi_t^{u_\phi}(y)=B_t(x-y)+(1-t)\Big(g_\phi(x)-g_\phi(y)\Big).
\end{equation}
Therefore,
\begin{equation}
\label{eq:injection}
\Vert\Phi_t^{u_\phi}(x)-\Phi_t^{u_\phi}(y)\Vert\ge\sigma_{min}(B_t)\Vert x-y\Vert-(1-t)\text{Lip}(g_\phi)\Vert x-y\Vert\ge m_A(1-(1-t)\kappa )\Vert x-y\Vert\ge m_A(1-\kappa )\Vert x-y\Vert
\end{equation}
This proves that \(\Phi_t^{u_\phi}\) is injective for all \(t\in[0,1]\).

Fix $t\in[0,1]$ and write $F=\Phi_t^{u_\phi}$ and $c=m_A(1-\kappa)>0$. Setting $y=x+\varepsilon h$ in (\ref{eq:injection}), dividing by $|\varepsilon|$, and letting $\varepsilon\to0$ gives $\|DF(x)h\|\ge c\|h\|$ for every $x,h\in\mathbb R^d$, so $DF(x)$ is nonsingular everywhere. Moreover, (\ref{eq:injection}) with $y=0$ gives
\[
\|F(x)\|\ge c\|x\|-\|F(0)\|
\longrightarrow\infty
\qquad\text{as }\|x\|\to\infty.
\]
By Hadamard's global inverse function theorem, $\Phi_t^{u_\phi}$ is a global $C^1$-diffeomorphism
of $\mathbb R^d$.

\subsection{Lineage-informed OT baselines}
\label{app:baselines}
In the main text, we have compared COT-FM against several lineage-informed dynamic OT baselines, including L-OT-CFM, sOT \citep{supervisedOT}, LOTUS \citep{lu2026lotus}, and Moslin-FM. In the main text, we trained COT-FM with 9000 optimization steps flow matching. For all these baselines except LOTUS (which is not a flow matching model), we first computed the coupling by their original method, and then trained the flow matching with 9000 optimization steps, all the training hyperparameters were the same as COT-FM. For LOTUS, we trained the NeuralODE part with 9000 optimization steps, and its pretrain, refinement stages as default.

\subsubsection{sOT, Moslin-FM}
sOT \citep{supervisedOT}, and moslin \citep{moslin2024} are originally static OT based methods. They only output a static transport plan, but no principled continuous time dynamics can be reconstructed. We extend these static baselines into dynamic methods to make the comparison fair.

The extension is straightforward. Each static methods output a coupling \(\pi\) where the lineage knowledge are encoded. We then train a flow matching model using \(\pi\) as the endpoint pair sampling distribution \((x_0,x_1)\sim\pi\), and \(x_t=(1-t)x_0+tx_1\) as the conditional path. The resulting flow is therefore a straightforward dynamic extension of the static method.

\subsubsection{L-OT-CFM}
Lineage-aware OT-CFM (L-OT-CFM) is a direct extension of OT-CFM. It encodes the lineage knowledge into the dynamic OT flow by modifying the transport cost. We adapt this baseline from Tracingflow \citep{sun2026tracingflow}. They first compute the transport cost between \(x,y\) by \(\Vert x-y\Vert^2\). Then, if the barcodes of \(x,y\) are different, a penalty \(p_0>1\) is multiplied to the cost. By doing this, the transport cost explicitly encourages transport between cells from the same lineage. In this work, we choose \(p_0=25\). Given the transport cost, L-OT-CFM does the same thing as OT-CFM. We first compute the OT coupling under the modified cost, then train a flow matching model with this coupling and constant speed straight conditional path. Note that, Tracingflow itself is a second order multi marginal method. It considered the optimal transport problem on the augmented \((x,v)\)-space rather than the state space. However, COT-FM and other baselines are first order methods on state space itself. Therefore, we adapt L-OT-CFM from Tracingflow instead of itself.

\subsubsection{LOTUS}
\label{app:LOTUS}
LOTUS \citep{lu2026lotus} is a simulation-based lineage-aware dynamic OT baseline. It can be viewed as an extension of DeepRUOT \citep{DeepRUOT}. DeepRUOT uses NeuralODEs \citep{NeuralODE} to solve the regularized unbalanced optimal transport (RUOT) problem
\begin{equation}
\begin{aligned}
    \mathrm{RUOT}&(\mu_0,\mu_1)
    =\inf_{\mu_t,v_t,g_t}\int_0^1\int_{\mathcal{X}}
    \Big(\frac{1}{2}\|v_t(x)\|^2+\Psi(g_t(x))\Big)
    \,d\mu_t(x)\,dt\\
    \text{s.t.}\quad
    &\partial_t\mu_t+\nabla\cdot(\mu_t v_t)
    =\frac{\sigma^2}{2}\Delta\mu_t+\mu_t g_t,\quad\mu_{t=0}=\mu_0,\quad \mu_{t=1}=\mu_1.
\end{aligned}
\label{eq:ruot}
\end{equation}
DeepRUOT reformulates this problem into a probability flow ODE with Fisher information regularization and parameterizes the dynamics using neural networks. The training objective of DeepRUOT consists of three loss terms,
\begin{equation}
    \mathcal{L}_{\mathrm{DeepRUOT}}
    =\lambda_{\mathrm{OT}}\mathcal{L}_{\mathrm{OT}}
    +\lambda_{\mathrm{mass}}\mathcal{L}_{\mathrm{mass}}
    +\lambda_{\mathrm{energy}}\mathcal{L}_{\mathrm{energy}}.
\end{equation}
The OT loss matches the predicted and observed cell distributions. The mass loss matches the predicted and observed cellular abundance at both local and global levels. The energy loss regularizes the dynamics according to the RUOT action functional. LOTUS introduces an additional clone-level OT loss to incorporate lineage information. Specifically, for each shared clone $c$, it computes the Sinkhorn divergence between the predicted and observed cell distributions within that clone. The clone-level loss is given by
\begin{equation}
    \mathcal{L}_{\mathrm{clone}}
    =\sum_{k=1}^{K}
    \frac{\sum_{c\in\mathcal{C}_k}n_{k,c}
    \mathrm{SD}_{\varepsilon}
    (\hat{\mu}_{t_k}^{c},\mu_{t_k}^{c})}
    {\sum_{c\in\mathcal{C}_k}n_{k,c}},
\end{equation}
where $\mathcal{C}_k$ denotes the set of shared clones in the current mini-batch, $n_{k,c}$ denotes the corresponding clone size, and $\hat{\mu}_{t_k}^{c}$ and $\mu_{t_k}^{c}$ denote the predicted and observed distributions of clone $c$, respectively. The resulting training objective is
\begin{equation}
    \mathcal{L}_{\mathrm{LOTUS}}
    =\mathcal{L}_{\mathrm{DeepRUOT}}
    +\lambda_{\mathrm{clone}}\mathcal{L}_{\mathrm{clone}}.
\end{equation}
Therefore, LOTUS can be viewed as a dynamic OT method which explicitly supervised the clonal consistency directly on the dynamics itself, instead of on the coupling. We then choose LOTUS as a baseline. However, LOTUS is simulation-based, which may encounter scalability issues on large dataset. In contrast, COT-FM is simulation-free. In the main text, we follow the default hyperparameter of LOTUS \((\lambda_\text{OT},\lambda_{\text{mass}},\lambda_{\text{energy}},\lambda_{\text{clone}})=(10,10,0.01,0.01)\). The code of LOTUS is not available, so we used the code of DeepRUOT and added the clone loss by ourselves.

\subsubsection{COT-straight.}
A flow matching model usually consists of two parts: the coupling and the conditional path. COT-FM uses static COT coupling and the pullback conditional path. The consistency between these two parts further leads to the static-dynamic equivalence. However, based on the existing static COT problem, a naive dynamic generalization is to use the straight conditional path \(x_t=(1-t)x_0+tx_1\). We call this baseline the COT-straight.

\subsection{Non-lineage-informed OT baselines}
In the main text, we also compared COT-FM against several baselines without lineage knowledge, including OT-CFM \citep{cfm_tong}, WFR-FM \citep{wfr_fm}, and action matching \cite{action_matching}. We trained these baselines with 9000 optimization steps, which is the same as COT-FM.

\subsection{Metrics}
\label{app:metrics}
Let $\hat{\mu}_t$ and $\mu_t$ denote the predicted and observed cell distributions at time $t$, and $\hat{\mu}_t^c$ and $\mu_t^c$ their respective distributions within clone $c$. All distributions are normalized to unit mass with equal cell weights. Since no relative mass error are computed, this normalization is also fair to unbalanced models.

For all clone-level metrics, we first average over eligible target time points within each clone and then average equally over clones,
\begin{equation}
    \mathrm{Score}
    =\frac{1}{|\mathcal{C}|}\sum_{c\in\mathcal{C}}
    \frac{1}{|\mathcal{T}_c|}\sum_{t\in\mathcal{T}_c}
    \mathrm{Score}_t^c,
\end{equation}
where $\mathcal{C}$ denotes the set of evaluated clones and $\mathcal{T}_c$ denotes the target time points at which clone $c$ has at least two cells at both the initial and target times. For Clone $W_2$, we average the squared distances and take the square root afterwards.

\textbf{Population \(W_2\).}
This metric measures how well the predicted dynamics recover the overall cell distribution, regardless of clonal identities. We compute the Wasserstein-2 distance
\begin{equation}
    W_2(\hat{\mu}_t,\mu_t)
    =\left(\inf_{\pi\in\Pi(\hat{\mu}_t,\mu_t)}
    \int\|x-y\|^2\,d\pi(x,y)\right)^{1/2},
\end{equation}
and average it over the evaluation time points.

\textbf{Clone \(W_2\).}
This metric measures whether the descendants of each clone are transported to their correct destinations. We compute the Wasserstein-2 distance within each clone,
\begin{equation}
    W_2(\hat{\mu}_t^c,\mu_t^c).
\end{equation}

\textbf{Clone energy.}
This metric measures the distributional discrepancy within each clone using pairwise Euclidean distances,
\begin{equation}
\begin{aligned}
    \mathrm{CE}(\hat{\mu}_t^c,\mu_t^c)
    ={}&2\mathbb{E}\|X-Y\|-\mathbb{E}\|X-X'\|-\mathbb{E}\|Y-Y'\|,
\end{aligned}
\end{equation}
where $X,X'\sim\hat{\mu}_t^c$ and $Y,Y'\sim\mu_t^c$ are independent samples. Compared with Clone $W_2$, Clone energy is generally less sensitive to large displacement errors affecting a small fraction of cells. It is more likely a measure of the statistical difference between the two distribution, and is not based on optimal transport itself.

\textbf{Normalized Rank.}
To evaluate whether a predicted clone can be correctly identified among all observed target clones, this metric measures the relative similarity of a transported clone to its observed descendants compared with all other clones at the target time point. We rank the $K_t$ candidate clones with at least two cells in ascending order of $\mathrm{CE}(\hat{\mu}_t^c,\mu_t^{c'})$. Let $r_t^c$ denote the rank of the correct clone. We define
\begin{equation}
    \mathrm{NR}_t^c=\frac{K_t-r_t^c}{K_t-1}.
\end{equation}
Ties receive their average rank. A score of $1$ indicates perfect retrieval, while random ranking has an expected score of $0.5$.

\textbf{Fate JS.}
This metric measures whether a transported clone reproduces the observed proportions of different cell fates among its descendants. We assign each predicted cell a soft cell-type label using the empirical type frequencies of its 15 nearest neighbors in the observed target population. Averaging these labels within each clone gives the predicted fate distribution $\hat{p}_t^c$. We compare it with the observed fate distribution $p_t^c$ using the Jensen--Shannon divergence,
\begin{equation}
    \mathrm{JS}_t^c
    =\frac12\mathrm{KL}(\hat{p}_t^c\|m)
    +\frac12\mathrm{KL}(p_t^c\|m),
    \qquad
    m=\frac{\hat{p}_t^c+p_t^c}{2}.
\end{equation}

\subsection{Synthetic datasets}
\label{app:synthetic_datasets}

We construct two synthetic datasets, each consisting of 150
clones with 20 cells per clone. To introduce correlations between
cells from the same clone, we generate the latent variables
\begin{equation}
    g_{c,i}=\sqrt{a}\,z_c+
    \sqrt{1-a}\,\epsilon_{c,i},
\end{equation}
where $z_c,\epsilon_{c,i}\sim\mathcal{N}(0,I_2)$ are independent
standard Gaussian variables, and $i$ denotes the cell index within
clone $c$.

\textbf{Branching dynamics.}
We simulate the differentiation of a common progenitor population into two distinct populations. We construct a time-dependent Gaussian mixture with cumulative distribution function
\begin{equation}
    F_t(y)=\frac12\Phi_{\mathcal{N}}\left(\frac{y-m(t)}{\sigma}\right)
    +\frac12\Phi_{\mathcal{N}}\left(\frac{y+m(t)}{\sigma}\right),
\end{equation}
where $\Phi_{\mathcal{N}}$ denotes the standard Gaussian cumulative distribution function and $m(t)=0.6t^2$. We generate continuous trajectories by preserving the quantile of each cell,
\begin{equation}
    y_{c,i}(t)=F_t^{-1}(\Phi_{\mathcal{N}}(g_{c,i,2})).
\end{equation}
We further introduce a global rotation and translation,
\begin{equation}
    x_{c,i}(t)=R(\Omega t)
    \begin{pmatrix}
        \sigma g_{c,i,1}\\
        y_{c,i}(t)
    \end{pmatrix}
    +\begin{pmatrix}t\\0\end{pmatrix},
\end{equation}
where $R(\theta)$ denotes the two-dimensional rotation matrix. By doing so, the overall dynamics can not be simply realized by naive optimal transport. We set $a=0.15$, $\sigma=0.12$ and $\Omega=0.35$.

\textbf{Converging dynamics.}
We simulate the convergence of two distinct populations into a common state. We adopt the same construction as in the branching dataset, with $m(t)=0.6(1-t)^2$ and $\Omega=0.55$. We equally divide the clones into two initial populations with origin labels $o_c\in\{0,1\}$ and set
\begin{equation}
\begin{aligned}
    y_{c,i}(0)&=0.6(2o_c-1)+\sigma g_{c,i,2},\\
    y_{c,i}(t)&=F_t^{-1}(F_0(y_{c,i}(0))).
\end{aligned}
\end{equation}
The remaining parameters are identical to those of the branching dataset.

For both datasets, we collect five snapshots at $t\in\{0,0.25,0.5,0.75,1\}$ and independently shuffle the cells at each time point. We only use the two endpoints for training and evaluate on the three unseen middle time points.

\subsection{Real datasets}
\label{app:real_datasets}
We evaluate COT-FM on two real-world single-cell RNA sequencing datasets with lineage barcodes. Each cell is represented by a 50D PCA feature vector.

\textbf{Mouse.}
The Mouse dataset is obtained from the hematopoietic differentiation experiment of \citep{weinreb2020lineage}. We use the processed dataset provided by CoSpar \citep{wang2022cospar}, which contains 49,116 barcoded cells collected on days 2, 4 and 6. We normalize the expression counts to 10,000 per cell, apply the $\log(1+x)$ transformation and select the 2,000 high variable genes. We then standardize each gene, clip the values to $[-10,10]$ and perform PCA.

\textbf{CLADES.}
The CLADES dataset is obtained from the human cord blood hematopoietic differentiation experiment of \citep{gao2025CLADES}. We retain 14,133 cells with valid clonal identities collected on days 3, 10 and 17. We then follow their preprocessing procedure. 

\textbf{Temporal setting.}
In the Full setting, we use all three snapshots for training. In the hold one out setting, we use only the initial and terminal snapshots for training and evaluate the prediction at the intermediate time point. For both datasets, gene selection, standardization and PCA are refitted exclusively on the training snapshots in the hold one out setting.

\textbf{Normalization.}
For both synthetic and real datasets, we normalize the cell states and time coordinates by
\begin{equation}
    \widetilde{x}=\frac{x-\mu}{s_x},
    \qquad
    \tau=\frac{t-t_{\min}}{t_{\max}-t_{\min}},
\end{equation}
where $\mu$ is the mean of all training cells and $s_x^2=\frac{1}{dN}\sum_{i=1}^{N}\|x_i-\mu\|^2$, with $N$ denoting the total number of training cells and $d$ the state dimension. All predictions are transformed back to the original coordinates before evaluation.

\subsection{Landmark weights.}
The landmark loss is defined as \(L_{\mathrm{lm}}(u)= \sum_{i=1}^{m}\omega_i\|u(x_i)-\Delta_i^{\mathrm{lm}}\|^2\), where $\omega$ controls the overall strength of landmark supervision. We assign equal total weight to each shared barcode and equal weight to all source cells within each barcode. Specifically, for a landmark $i$ associated with barcode $b$, we set \(\omega_i = \frac{\omega}{B n_b}\), where $B$ is the number of shared barcodes and $n_b$ is the number of source cells carrying barcode $b$. This ensures that $\sum_{i=1}^{m}\omega_i=\omega$ and prevents larger clones from dominating the landmark loss.

\subsection{Training hyperparameters}
All training hyperparameters are listed in Table \ref{tab:hyperparameter} and shared across all experiments.
\begin{table}[htbp]
\centering
\caption{COT-FM training hyperparameters.}
\label{tab:hyperparameter}
\resizebox{0.4\linewidth}{!}{%
\begin{tabular}{@{}lc@{}}
\toprule
Parameter & Value \\
\midrule
Landmark loss weight $\omega$ & $8$ \\
Affine regularization $\rho$ & $0.25$ \\
Minimum singular value threshold $\delta$ & $0.35$ \\
Lipschitz coefficient $\kappa$ & $0.65$ \\
Fixed-point tolerance $\epsilon$ & $2\times10^{-6}$ \\
Alternating optimization rounds $N_{\mathrm{alt}}$ & $6$ \\
Deformation updates per round $N_u$ & $200$ \\
\bottomrule
\end{tabular}%
}
\end{table}

\section{Additional results}
\label{sec:additional results}

\subsection{Full baseline results}
\label{app:full baseline results}
To complement the results in Section \ref{sec:full barcode}, we further compare COT-FM with several lineage-informed baselines under the full barcode setting. As shown in Table \ref{tab:real-full-all-barcode-lineage}, in the full time point setting, COT-FM achieves best or second best performance to all baselines. 
  
\begin{table}[ht]
  \centering
  \caption{Full time point experiments against lineage-informed baselines with all barcodes available.}
  \label{tab:real-full-all-barcode-lineage}
  \resizebox{0.9\columnwidth}{!}{%
\begin{tabular}{llccccc}
\toprule
Dataset & Method & \shortstack{Population $W_2$\\($\downarrow$)} & \shortstack{Clone Energy\\($\downarrow$)} & \shortstack{Clone $W_2$\\($\downarrow$)} & \shortstack{Normalized rank\\($\uparrow$)} & \shortstack{Fate JS\\($\downarrow$)} \\
\midrule
\multirow{5}{*}{Mouse} & L-OT-CFM & $3.820\!\pm\!0.002$ & $\mathbf{8.123\!\pm\!0.057}$ & $\mathbf{8.302\!\pm\!0.023}$ & $\mathbf{0.670\!\pm\!0.005}$ & $\underline{0.256\!\pm\!0.001}$ \\
 & sOT & $\underline{3.796\!\pm\!0.005}$ & $9.841\!\pm\!0.027$ & $9.022\!\pm\!0.011$ & $0.565\!\pm\!0.002$ & $0.325\!\pm\!0.003$ \\
 & Moslin-FM & $3.808\!\pm\!0.006$ & $10.257\!\pm\!0.017$ & $9.231\!\pm\!0.011$ & $0.541\!\pm\!0.001$ & $0.343\!\pm\!0.002$ \\
 & LOTUS & $6.795\!\pm\!5.779$ & $9.126\!\pm\!2.229$ & $8.712\!\pm\!1.973$ & $0.612\!\pm\!0.119$ & $0.282\!\pm\!0.074$ \\
 & COT-FM & $\mathbf{3.774\!\pm\!0.003}$ & $\underline{8.691\!\pm\!0.019}$ & $\underline{8.323\!\pm\!0.010}$ & $\underline{0.659\!\pm\!0.002}$ & $\mathbf{0.255\!\pm\!0.003}$ \\
\midrule
\multirow{5}{*}{CLADES} & L-OT-CFM & $3.026\!\pm\!0.028$ & $\mathbf{6.565\!\pm\!0.192}$ & $\underline{7.383\!\pm\!0.095}$ & $\mathbf{0.701\!\pm\!0.015}$ & $\underline{0.260\!\pm\!0.010}$ \\
 & sOT & $\underline{3.007\!\pm\!0.050}$ & $7.267\!\pm\!0.124$ & $7.641\!\pm\!0.073$ & $0.624\!\pm\!0.008$ & $0.327\!\pm\!0.011$ \\
 & Moslin-FM & $3.021\!\pm\!0.023$ & $7.356\!\pm\!0.101$ & $7.777\!\pm\!0.050$ & $0.620\!\pm\!0.007$ & $0.296\!\pm\!0.003$ \\
 & LOTUS & $7.474\!\pm\!0.957$ & $9.303\!\pm\!2.318$ & $8.879\!\pm\!1.363$ & $0.663\!\pm\!0.078$ & $0.308\!\pm\!0.075$ \\
 & COT-FM & $\mathbf{2.942\!\pm\!0.042}$ & $\underline{6.781\!\pm\!0.099}$ & $\mathbf{7.255\!\pm\!0.049}$ & $\underline{0.697\!\pm\!0.004}$ & $\mathbf{0.242\!\pm\!0.009}$ \\
\bottomrule
\end{tabular}%
  }
\end{table}

As shown in Table \ref{tab:real-hoo-all-barcode-lineage}, in the hold one out setting, COT-FM achieves the best performance on all metrics. These results further demonstrate the effectiveness of COT-FM under the full barcode setting.

\begin{table}[htbp]
  \centering
  \caption{Hold one out experiments against lineage-informed baselines with all barcodes available.}
  \label{tab:real-hoo-all-barcode-lineage}
  \resizebox{0.9\columnwidth}{!}{%
\begin{tabular}{llccccc}
\toprule
Dataset & Method & \shortstack{Population $W_2$\\($\downarrow$)} & \shortstack{Clone Energy\\($\downarrow$)} & \shortstack{Clone $W_2$\\($\downarrow$)} & \shortstack{Normalized rank\\($\uparrow$)} & \shortstack{Fate JS\\($\downarrow$)} \\
\midrule
\multirow{5}{*}{Mouse} & L-OT-CFM & $4.198\!\pm\!0.003$ & $\underline{9.287\!\pm\!0.063}$ & $8.224\!\pm\!0.032$ & $\underline{0.573\!\pm\!0.003}$ & $\underline{0.282\!\pm\!0.004}$ \\
 & sOT & $4.166\!\pm\!0.003$ & $9.702\!\pm\!0.012$ & $8.405\!\pm\!0.008$ & $0.551\!\pm\!0.001$ & $0.312\!\pm\!0.002$ \\
 & Moslin-FM & $\underline{4.148\!\pm\!0.005}$ & $9.546\!\pm\!0.020$ & $8.298\!\pm\!0.011$ & $0.548\!\pm\!0.001$ & $0.305\!\pm\!0.002$ \\
 & LOTUS & $4.736\!\pm\!1.224$ & $9.315\!\pm\!0.419$ & $\underline{7.989\!\pm\!0.215}$ & $0.555\!\pm\!0.036$ & $0.296\!\pm\!0.029$ \\
 & COT-FM & $\mathbf{3.995\!\pm\!0.005}$ & $\mathbf{8.158\!\pm\!0.021}$ & $\mathbf{7.627\!\pm\!0.011}$ & $\mathbf{0.662\!\pm\!0.002}$ & $\mathbf{0.237\!\pm\!0.001}$ \\
\midrule
\multirow{5}{*}{CLADES} & L-OT-CFM & $\underline{5.333\!\pm\!0.010}$ & $\underline{8.996\!\pm\!0.018}$ & $\underline{7.878\!\pm\!0.018}$ & $\underline{0.573\!\pm\!0.003}$ & $\underline{0.399\!\pm\!0.009}$ \\
 & sOT & $5.338\!\pm\!0.015$ & $9.290\!\pm\!0.063$ & $7.995\!\pm\!0.025$ & $0.555\!\pm\!0.004$ & $0.448\!\pm\!0.007$ \\
 & Moslin-FM & $5.334\!\pm\!0.033$ & $9.101\!\pm\!0.064$ & $7.881\!\pm\!0.036$ & $0.558\!\pm\!0.003$ & $0.448\!\pm\!0.011$ \\
 & LOTUS & $7.871\!\pm\!3.676$ & $11.168\!\pm\!3.948$ & $8.801\!\pm\!1.883$ & $0.567\!\pm\!0.119$ & $0.420\!\pm\!0.156$ \\
 & COT-FM & $\mathbf{5.285\!\pm\!0.013}$ & $\mathbf{7.663\!\pm\!0.055}$ & $\mathbf{7.152\!\pm\!0.029}$ & $\mathbf{0.645\!\pm\!0.003}$ & $\mathbf{0.357\!\pm\!0.007}$ \\
\bottomrule
\end{tabular}%
  }
\end{table}

\subsection{Ablation study}
\label{app:ablation}
\subsubsection{Weight \(\alpha\)}
We study the sensitivity of COT-FM to the weight \(\alpha\). It can be understood as a confidence of the given landmarks. With \(\alpha=0\), we recover the standard OT-CFM. We test the sensitivity of \(\alpha\) on CLADES under hold one out experiments with full barcodes. As shown in Table \ref{tab:CLADES-full-barcode-alpha-main}, \(\alpha\) does not significantly affect the distribution matching performance (the population \(W_2\)), and only extremely small \(\alpha\) (0.1 in the table) gives significantly different results in lineage-based metrics. Other \(\alpha\) performs similarly, demonstrating that once the lineage knowledge has been enough encoded through the deformation field, COT-FM is not very sensitive to \(\alpha\). In the main text, we use \(\alpha=0.75\) for Mouse, and \(\alpha=0.5\) for CLADES.

\begin{table*}[htbp]
\centering
\caption{Sensitivity of COT-FM to $\alpha$ on CLADES.}
\label{tab:CLADES-full-barcode-alpha-main}
\begin{tabular*}{0.9\linewidth}{@{\extracolsep{\fill}}cccccc@{}}
\toprule
$\alpha$ & Population $W_2$ $\downarrow$ & Clone Energy $\downarrow$ & Clone $W_2$ $\downarrow$ & Normalized rank $\uparrow$ & Fate JS $\downarrow$ \\
\midrule
$0.10$ & $5.303 \pm 0.008$ & $8.723 \pm 0.090$ & $7.728 \pm 0.043$ & $0.582 \pm 0.007$ & $0.406 \pm 0.016$ \\
$0.30$ & $5.313 \pm 0.015$ & $7.496 \pm 0.059$ & $7.060 \pm 0.024$ & $0.660 \pm 0.003$ & $0.338 \pm 0.004$ \\
$0.50$ & $5.285 \pm 0.013$ & $7.663 \pm 0.055$ & $7.152 \pm 0.029$ & $0.645 \pm 0.003$ & $0.357 \pm 0.007$ \\
$0.70$ & $5.262 \pm 0.020$ & $7.927 \pm 0.119$ & $7.236 \pm 0.058$ & $0.636 \pm 0.007$ & $0.369 \pm 0.010$ \\
$0.90$ & $5.268 \pm 0.014$ & $7.640 \pm 0.061$ & $7.139 \pm 0.036$ & $0.655 \pm 0.003$ & $0.346 \pm 0.008$ \\
$0.95$ & $5.251 \pm 0.012$ & $7.567 \pm 0.032$ & $7.108 \pm 0.025$ & $0.655 \pm 0.002$ & $0.349 \pm 0.007$ \\
\bottomrule
\end{tabular*}
\end{table*}

\subsubsection{Straight conditional path on real data}
Under the same experimental setting as the hold one out experiments in the main text, we evaluate COT-straight also on the two real datasets. We observe consistent improvement of COT-FM against COT-straight. These further demonstrate the contribution of the pullback conditional path.
\begin{table*}[htbp]
\centering
\caption{Conditional path ablation on real datasets.}
\label{tab:path_ablation_hoo}
\resizebox{0.9\textwidth}{!}{%
\begin{tabular}{@{}lllccccc@{}}
\toprule
Dataset & Barcodes & Method & Population $W_2\downarrow$ & Clone Energy $\downarrow$ & Clone $W_2\downarrow$ & Normalized rank $\uparrow$ & Fate JS $\downarrow$ \\
\midrule
Mouse & All & COT-straight & $4.113 \pm 0.003$ & $8.546 \pm 0.014$ & $7.763 \pm 0.008$ & $0.617 \pm 0.001$ & $0.245 \pm 0.001$ \\
 &  & COT-FM & $3.995 \pm 0.005$ & $8.158 \pm 0.021$ & $7.627 \pm 0.011$ & $0.662 \pm 0.002$ & $0.237 \pm 0.001$ \\
\midrule
CLADES & All & COT-straight & $5.362 \pm 0.011$ & $7.941 \pm 0.018$ & $7.192 \pm 0.011$ & $0.634 \pm 0.001$ & $0.387 \pm 0.002$ \\
 &  & COT-FM & $5.285 \pm 0.013$ & $7.663 \pm 0.055$ & $7.152 \pm 0.029$ & $0.645 \pm 0.003$ & $0.357 \pm 0.007$ \\
\midrule
Mouse & Partial & COT-straight & $4.116 \pm 0.010$ & $8.499 \pm 0.024$ & $7.734 \pm 0.017$ & $0.618 \pm 0.001$ & $0.244 \pm 0.002$ \\
 &  & COT-FM & $3.988 \pm 0.003$ & $8.066 \pm 0.027$ & $7.564 \pm 0.012$ & $0.662 \pm 0.003$ & $0.235 \pm 0.002$ \\
\midrule
CLADES & Partial & COT-straight & $5.337 \pm 0.024$ & $8.370 \pm 0.250$ & $7.408 \pm 0.136$ & $0.602 \pm 0.018$ & $0.408 \pm 0.012$ \\
 &  & COT-FM & $5.221 \pm 0.027$ & $7.996 \pm 0.273$ & $7.266 \pm 0.141$ & $0.616 \pm 0.021$ & $0.380 \pm 0.030$ \\
\bottomrule
\end{tabular}%
}
\end{table*}

\subsubsection{Minibatch}
\label{app:minibatch}
To save memory, the minibatch-OT trick is widely used in OT-based algorithms \citep{cfm_tong,wfr_fm}. We ablate the effect of the minibatch block size on Mouse data. As shown in Table \ref{tab:mouse-minibatch}, the performance are stable under different batch sizes. In the main text, we use minibatch size 2000.

\begin{table*}[htbp]
\centering
\caption{Mouse hold one out experiment with partial barcode supervision and COT-FM ($\alpha=0.75$). Full denotes no minibatch.}
\label{tab:mouse-minibatch}
\resizebox{0.9\linewidth}{!}{%
\begin{tabular}{@{}rccccc@{}}
\toprule
OT block & Population $W_2$ $\downarrow$ & Clone Energy $\downarrow$ & Clone $W_2$ $\downarrow$ & Normalized rank $\uparrow$ & Fate JS $\downarrow$ \\
\midrule
Full & $4.000 \pm 0.007$ & $8.140 \pm 0.068$ & $7.613 \pm 0.032$ & $0.662 \pm 0.006$ & $0.236 \pm 0.003$ \\
\midrule
500 & $3.994 \pm 0.008$ & $7.970 \pm 0.052$ & $7.519 \pm 0.030$ & $0.664 \pm 0.004$ & $0.231 \pm 0.003$ \\
1000 & $3.993 \pm 0.006$ & $8.002 \pm 0.053$ & $7.535 \pm 0.034$ & $0.665 \pm 0.005$ & $0.232 \pm 0.004$ \\
2000 & $3.988 \pm 0.003$ & $8.066 \pm 0.027$ & $7.564 \pm 0.012$ & $0.662 \pm 0.003$ & $0.235 \pm 0.002$ \\
4000 & $3.995 \pm 0.005$ & $8.056 \pm 0.049$ & $7.557 \pm 0.021$ & $0.663 \pm 0.004$ & $0.234 \pm 0.002$ \\
\bottomrule
\end{tabular}}
\end{table*}

\subsection{Scalability}
We test the scalability of COT-FM on different size datasets. We use CLADES data, and downsample or upsample its day3 day17 to 5000, 10000, 15000, 20000, 25000, 30000 cells per time point. We then train OT-CFM \citep{cfm_tong}, COT-straight and COT-FM on it with minibatch size 2000, and LOTUS \citep{lu2026lotus}. We report the computation time and the peak memory use in Table \ref{tab:CLADES-scalability}. We set a runtime limit of 2 hours and report methods exceeding this limit as \(>2\,\mathrm{h}\).

The gap between OT-CFM and COT-straight can be explained by the extra computation of iteratively optimizing the COT plan and the deformation field against just solving one OT coupling. The gap between COT-FM and COT-straight can be explained by the extra computation of JVP and fixed point iteration in the pullback flow matching against conventional flow matching. The gap between three flow matching based algorithms and LOTUS, which is simulation-based NeuralODE, highlights the efficiency of simulation-free algorithms. 
\begin{table}[ht]
\centering
\caption{Scalability on CLADES. We report total runtime and peak GPU memory (mean $\pm$ standard deviation over 5 seeds).}
\label{tab:CLADES-scalability}
\vspace{4pt}
\setlength{\tabcolsep}{4pt}
\renewcommand{\arraystretch}{1.15}
\resizebox{0.9\textwidth}{!}{%
\begin{tabular}{@{}llcccccc@{}}
\toprule
\multirow{2}{*}{Algorithm} & \multirow{2}{*}{Metric} & \multicolumn{6}{c}{Cells per endpoint} \\
\cmidrule(lr){3-8}
 & & 5,000 & 10,000 & 15,000 & 20,000 & 25,000 & 30,000 \\
\midrule
\multirow{2}{*}{OT-CFM} & Time (s) & $89.31 \pm 4.46$ & $95.50 \pm 2.35$ & $107.41 \pm 4.51$ & $110.42 \pm 6.97$ & $110.84 \pm 5.83$ & $113.18 \pm 2.24$ \\
 & Mem (GB) & $0.62 \pm 0.00$ & $0.78 \pm 0.00$ & $0.77 \pm 0.00$ & $0.93 \pm 0.00$ & $1.03 \pm 0.00$ & $1.13 \pm 0.00$ \\
\midrule
\multirow{2}{*}{COT-straight} & Time (s) & $205.56 \pm 1.20$ & $211.88 \pm 2.63$ & $222.39 \pm 2.87$ & $225.87 \pm 2.53$ & $229.57 \pm 3.29$ & $231.85 \pm 5.00$ \\
 & Mem (GB) & $0.72 \pm 0.00$ & $0.87 \pm 0.00$ & $0.92 \pm 0.00$ & $1.13 \pm 0.00$ & $1.20 \pm 0.00$ & $1.25 \pm 0.00$ \\
\midrule
\multirow{2}{*}{COT-FM} & Time (s) & $590.72 \pm 25.93$ & $592.59 \pm 8.00$ & $606.48 \pm 3.57$ & $630.09 \pm 1.76$ & $626.32 \pm 9.11$ & $617.85 \pm 12.03$ \\
 & Mem (GB) & $0.72 \pm 0.00$ & $0.87 \pm 0.00$ & $0.92 \pm 0.00$ & $1.13 \pm 0.00$ & $1.20 \pm 0.00$ & $1.25 \pm 0.00$ \\
\midrule
\multirow{2}{*}{LOTUS}
 & Time (s) & $>2\,\mathrm{h}$ & $>2\,\mathrm{h}$ & $>2\,\mathrm{h}$ & $>2\,\mathrm{h}$ & $>2\,\mathrm{h}$ & $>2\,\mathrm{h}$ \\
 & Mem (GB) & $0.82 \pm 0.00$ & $0.86 \pm 0.00$ & $0.88 \pm 0.00$ & $0.90 \pm 0.00$ & $0.95 \pm 0.00$ & $0.96 \pm 0.00$ \\
\bottomrule
\end{tabular}%
}
\end{table}

\subsection{Barcode visibility}
\label{app:barcode_visibility}
\begin{figure*}[htbp]
    \centering
    \includegraphics[width=0.8\textwidth]{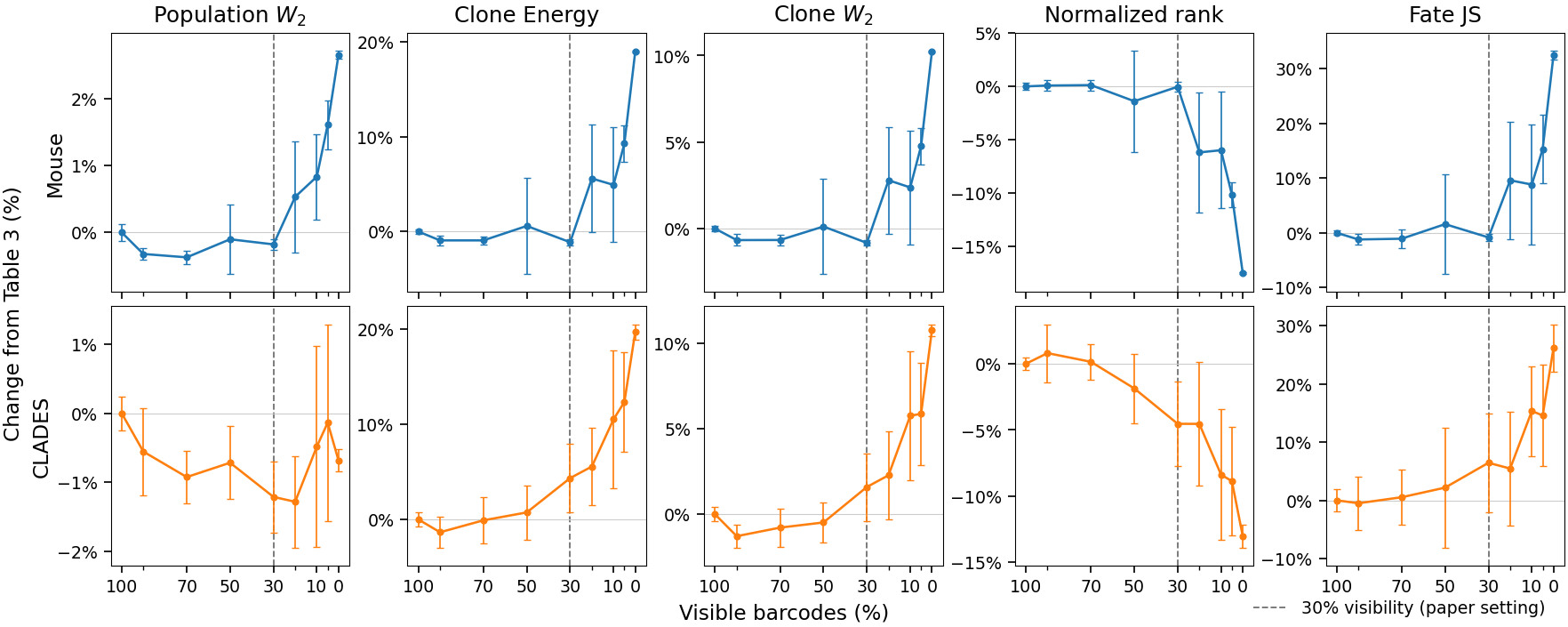}
    \caption{Ablation on barcode visibility.}
    \label{fig:barcode_visibility}
\end{figure*}

We evaluate how the performance of COT-FM degrades as the fraction of visible barcodes decreases. For each visibility level, we randomly mask barcodes and perform hold one out training and inference across five random seeds. We report the mean and standard deviation of the relative errors with respect to the full barcode hold one out setting in the main text. As shown in Figure \ref{fig:barcode_visibility}, population \(W_2\), which is independent of lineage information, remains stable as barcode visibility decreases. On both datasets, performance degradation is minimal when more than 30\% of barcodes are visible and becomes more pronounced at lower visibility levels. These results suggest that incorporating barcode information enables COT-FM to learn more lineage-consistent dynamics and empirically demonstrate its ability to generalize to unseen clonal lineages. In particular, the barcode information has little effect on the population-level dynamics learned by COT-FM.

\section{Relation to other algorithms}
\label{sec:relation}
\subsection{OT-CFM}

COT-FM can be viewed as a generalization of OT-CFM \citep{cfm_tong} to deformation-induced coordinates. Indeed, for a fixed $u\in\mathcal U_{\mathrm{inv}}$, let $\pi_u$ minimize the static COT objective \eqref{eq:cot-objective} over $\pi$. By \eqref{eq:cot-equivalent-objective},
\begin{equation}
    \gamma_u=(T_u^\alpha,\mathrm{Id})_\#\pi_u
\end{equation}
is an optimal coupling between $(T_u^\alpha)_\#\mu_0$ and $\mu_1$ under the squared Euclidean cost. COT-FM therefore performs straight-line interpolation in the transformed coordinates and pulls the resulting conditional paths back to the original space.

In particular, when $\alpha=0$, which means no prior correspondence knowledge are used, the transport coupling reduces to a standard Wasserstein OT coupling, and
\begin{equation}
    \Phi_t^u=\mathrm{Id},\qquad
    L_u(t,x,v)=\|v\|^2,\qquad
    x_t=(1-t)x_0+tx_1.
\end{equation}
The JVP objective also reduces to the standard flow matching objective
\begin{equation}
    \mathcal L_{\mathrm{JVP}}(\theta)
    =\mathbb E_{t,(x_0,x_1)\sim\pi_u}
    \left[\|v_\theta(t,x_t)-(x_1-x_0)\|^2\right].
\end{equation}
Hence, COT-FM recovers deterministic OT-CFM as a special case. However, algorithmically, one can not simply set \(\alpha=0\) in our COT-FM to recover OT-CFM. Because we parameterize \(u_\phi(x)=\frac{S_\phi(x)-x}{\alpha}\), so we can not set \(\alpha=0\).

\subsection{Coupled OT}

Static Coupled OT (COT) \citep{gu2026coupledoptimaltransportlandmark} jointly optimizes a transport coupling $\pi$ and a deformation field $u$, leaving the continuous-time evolution between the endpoints unspecified. COT-FM extends this formulation to a principled dynamic form and proved the static--dynamic equivalence (Theorem \ref{thm:static-dynamic}).

A straightforward alternative is to combine the COT coupling with straight conditional paths, as in our COT-straight baseline. We show that such paths generally incur a larger transport action than the pullback conditional paths. For fixed $u$ and endpoints $(x_0,x_1)$, define the action of an absolutely continuous path $x$ by
\begin{equation}
    \mathcal A_u[x]
    :=\int_0^1 L_u(t,x_t,\dot x_t)\,dt
    =\int_0^1\left\|
    \frac{d}{dt}\Phi_t^u(x_t)
    \right\|^2dt.
\end{equation}
Let $\ell_t=(1-t)x_0+tx_1$ denote the straight path and $x_t^{\mathrm{pb}}$ the pullback path defined in \eqref{eq:pullback-path}. Their discrepancy in the transformed coordinates is
\begin{equation}
    r_t:=\Phi_t^u(\ell_t)-\Phi_t^u(x_t^{\mathrm{pb}})
    =\alpha(1-t)\bigl(u(\ell_t)-u(x_0)\bigr).
\end{equation}
Since $r_0=r_1=0$ and
$\frac{d}{dt}\Phi_t^u(x_t^{\mathrm{pb}})=x_1-T_u^\alpha(x_0)=:d$
is constant, we obtain
\begin{equation}
\begin{aligned}
    \mathcal A_u[\ell]-\mathcal A_u[x^{\mathrm{pb}}]
    &=\int_0^1
    \left(\|d+\dot r_t\|^2-\|d\|^2\right)dt\\
    &=2\langle d,r_1-r_0\rangle
    +\int_0^1\|\dot r_t\|^2dt\\
    &=\int_0^1\|\dot r_t\|^2dt\geq 0.
\end{aligned}
\end{equation}
For $\alpha>0$, equality holds if and only if $u$ is constant along the straight segment connecting $x_0$ and $x_1$. This provides a variational and theoretical justification for the pullback conditional path. Empirically, we also compared the pullback conditional path and the straight path in \ref{app:ablation}.

\subsection{Supervised OT}

Supervised OT (sOT) \citep{supervisedOT} is a static OT approache that incorporate prior correspondence knowledge. sOT imposes hard constraints on the transport coupling by prohibiting transport between incompatible pairs. It focuses on recovering endpoint correspondences and provide no intrinsic variational principle for reconstructing continuous time dynamics between snapshots. In the main text, we extended it to continuous time dynamic via flow matching with straight conditional path. This makes it possible to be compared with COT-FM.

sOT imposes correspondence supervision directly on observed pairs. COT-FM instead encodes such knowledge through a spatially coherent deformation field defined over the entire state space. Even for an unlabeled cell $x$, the learned deformation $u(x)$ directly influences both its transport cost and its conditional path. This provides an explicit mechanism for propagating limited correspondence knowledge to unlabeled cells. Moreover, the static--dynamic equivalence of COT provides a principled foundation for reconstructing continuous time dynamics consistent with such knowledge.

\subsection{moslin}
Moslin \citep{moslin2024} integrates lineage tracing with single-cell gene expression via entropically regularized Fused Gromov-Wasserstein (FGW) optimal transport. It is mainly designed for independent clonal evolution (ICE) experiments, where lineage records are comparable within each individual but not directly across individuals sampled at different time points. Lineage information is instead encoded as within-time-point pairwise tree or barcode distances. Their method also applies directly to clone resampling (CR) data in our setting. By balancing the Wasserstein expression cost with a Gromov-Wasserstein lineage-consistency term, moslin outputs static discrete couplings between observed cells at adjacent time points. We extended moslin to continuous time dynamics via flow matching with straight conditional path (Moslin-FM), making it a natural and meaningful OT-based lineage-tracing baseline.

COT-FM differs from moslin in how cellular dynamics are modeled and how lineage supervision is utilized in the transport problem. Moslin is a static method that estimates endpoint couplings between adjacent time points rather than directly learning a continuous time velocity field. In contrast, COT-FM extends static COT to continuous time via a dynamic variational formulation proven equivalent to static COT. COT-FM also constructs geometry-aware pullback conditional paths, incorporating lineage knowledge into both coupling and conditional path.

\subsection{CoSpar}

CoSpar \citep{wang2022cospar} infers a transition map $T$ between two observed populations by promoting sparsity and local coherence of cellular transitions. Its optimization problem can be summarized as
\begin{equation}
\begin{aligned}
    \min_{T\geq 0}\quad
    &\|T\|_1+\lambda\|LT\|_2\\
    \text{s.t.}\quad
    &\|P_1-P_0T\|_2\leq\epsilon,
\end{aligned}
\end{equation}
together with normalization constraints, where $L$ is the graph Laplacian of the cell similarity graph and $P_0,P_1$ represent the smoothed clonal density profiles at the two time points. Intuitively, CoSpar seeks a sparse and smooth transition map \(T\) that preserves clonal identities across time points as closely as \(\epsilon\). The lineage knowledge is injected through the constraint.

Unlike OT-based methods, CoSpar estimates a transition map $T$ rather than a transport plan. Neither its constrained optimization problem nor its algorithmic implementation guarantees that the two marginals of the induced transport plan coincide with the observed snapshots. Even with row normalization, only the source marginal is guaranteed. Consequently, CoSpar is primarily suited to predicting cell fates and cellular transitions, without guaranteeing static alignment between snapshots or continuous time transport from one snapshot to another. In this sense, CoSpar prioritizes lineage consistency at the expense of guaranteed population-level marginal consistency. 

In contrast, dynamic OT methods first enforce population-level consistency by requiring the flow to transport one observed snapshot to another. COT-FM further incorporates lineage information to reconstruct more accurate lineage-level dynamics while preserving population-level marginal consistency.

\subsection{LOTUS}
LOTUS \citep{lu2026lotus} extends the regularized unbalanced OT framework of DeepRUOT \citep{DeepRUOT} by introducing an additional clone-level OT loss that penalizes discrepancies between predicted and observed descendant distributions within each clone. Different to other baselines, LOTUS is a lineage-aware dynamic OT baseline, which reconstruct continuous time dynamics instead of providing static coupling. It uses NeuralODE \citep{NeuralODE} framework for training. For details, please see \ref{app:LOTUS}.

The main difference between COT-FM and LOTUS is that COT-FM is simulation-free, while LOTUS is not. LOTUS needs to simulate trajectories and back propagates through it during training, which may lead to scalability issue (Table \ref{tab:CLADES-scalability}). In contrast, COT-FM is based on flow matching, which is relatively efficient and more scalable.

\section{Interpretation of the dynamic cost}
\label{sec:interpretation of dynamic cost}
\subsection{Choice of linear interpolation}
The interpolation in (\ref{eq:time-map}) follows the minimum kinetic energy principle in $\mathcal H=L^2(\mu_0;\mathbb R^d)$. Indeed, for any absolutely continuous path $\Psi_t$ in $\mathcal H$ connecting $T_u^\alpha$ and $\mathrm{Id}$, the Cauchy--Schwarz inequality gives
\[
\int_0^1\|\partial_t\Psi_t\|_{\mathcal H}^2dt
\geq \|\mathrm{Id}-T_u^\alpha\|_{\mathcal H}^2
=\alpha^2\int_{\mathcal X}\|u(x)\|^2d\mu_0(x),
\]
with equality attained precisely by the linear interpolation $\Phi_t^u=(1-t)T_u^\alpha+t\mathrm{Id}$. It is therefore a straightforward choice of the interpolation of the partial deformation and identity with nice understanding. 

\subsection{The intuitive interpretation of the dynamic cost}
The Lagrangian $L_u$ admits a natural geometric interpretation as the kinetic energy of the residual transport relative to a moving, deformation-induced reference frame. To see this, define the deformation-induced velocity field \(v_{\mathrm{def}}(t,x)\). This velocity describes the motion of the reference frame itself: a particle following $v_{\mathrm{def}}$ remains stationary in the transformed coordinates $\Phi_t^u(x_t)\equiv z$, and hence moves entirely according to the prescribed deformation. It can be derived by taking derivative
\begin{equation}
0=\frac{\mathrm{d}}{\mathrm{d}t}\Phi_t^u(x_t)=M_t(x_t)\dot{x}_t+\partial_t\Phi_t^u(x_t).
\end{equation}
Therefore, we have
\begin{equation}
    v_{\mathrm{def}}(t,x)
    = -M_t(x)^{-1}\partial_t\Phi_t^u(x)
    = \alpha M_t(x)^{-1}u(x).
\end{equation}

Furthermore, the Jacobian $M_t(x)$ induces a time-dependent Riemannian metric
\begin{equation}
    G_t(x):=M_t(x)^\top M_t(x),
\end{equation}
which characterizes how the deformation locally stretches, compresses, or shears different directions. Consequently, the Lagrangian can be rewritten as
\begin{equation}
    L_u(t,x,v)
    =\bigl(v-v_{\mathrm{def}}(t,x)\bigr)^\top
    G_t(x)
    \bigl(v-v_{\mathrm{def}}(t,x)\bigr).
\end{equation}
Thus, the dynamic cost penalizes deviations of the actual particle velocity \(v\) from the deformation-induced motion \(v_{\mathrm{def}}\), measured under the metric determined by the local deformation \(G_t(x)\). In particular, particles following the deformation have exactly zero transport cost. Only the additional motion required to align the distributions contributes to the transport energy.

\begin{figure*}[htbp]
    \centering
    \includegraphics[width=0.8\textwidth]{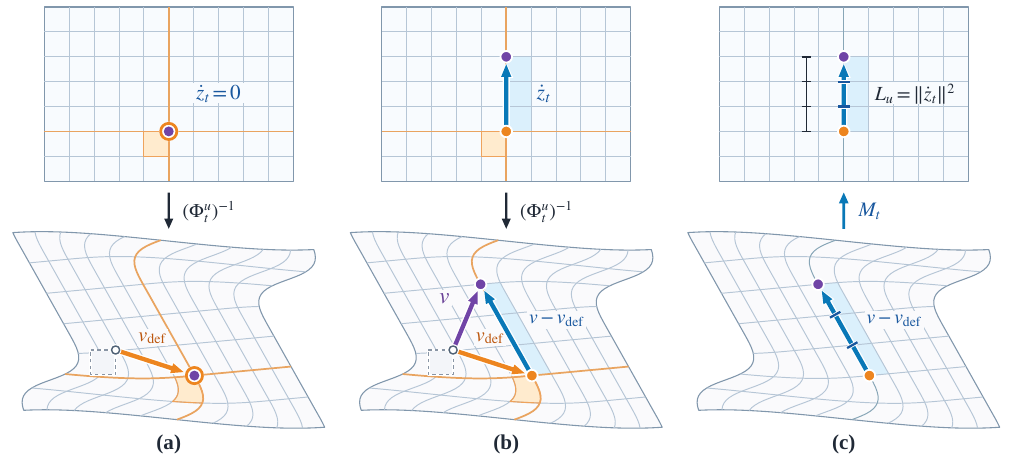}
    \caption{Lagrangian intuition.}
    \label{fig:intuition}
\end{figure*}

Equivalently, for any particle trajectory $x_t$ with $\dot x_t=v_t(x_t)$, the transformed trajectory $z_t=\Phi_t^u(x_t)$ satisfies
\begin{equation}
    \dot z_t
    =M_t(x_t)\dot x_t-\alpha u(x_t),
    \qquad
    L_u(t,x_t,\dot x_t)=\|\dot z_t\|^2.
\end{equation}
The proposed dynamic cost is precisely the standard quadratic kinetic energy in the deformation-induced coordinates, pulled back to the original space. An intuitive illustration is provided in Figure \ref{fig:intuition}.

\section{Pseudocode}
\label{sec:pseudocode}

\begin{algorithm}[ht]
\caption{Affine initialization}
\label{alg:affine-init}
\begin{algorithmic}[1]
\Require Landmarks $\mathcal S=\{(\xi_r,\eta_r)\}_{r=1}^m$;
         $\rho>0$, $0<\delta<1$, $0<\alpha\leq1$.
\State $(A,b)\leftarrow\arg\min_{A,b}
       \sum_{r=1}^m\|A\xi_r+b-[(1-\alpha)\xi_r+\alpha \eta_r]\|^2
       +\rho\|A-I\|_F^2$
\State $m_A\leftarrow\inf_{t\in[0,1]}
       \sigma_{\min}(tI+(1-t)A)$
\While{$m_A<\delta$}
    \State $A\leftarrow(A+I)/2$
    \State $m_A\leftarrow\inf_{t\in[0,1]}
           \sigma_{\min}(tI+(1-t)A)$
\EndWhile
\State \Return $A,b,m_A$.
\end{algorithmic}
\end{algorithm}

\begin{algorithm}[t]
\caption{Static COT solver}
\label{alg:static-cot}
\begin{algorithmic}[1]
\Require Datasets $X=\{x_i\}_{i=1}^{n_0}$,
         $Y=\{y_j\}_{j=1}^{n_1}$;
         landmarks $\mathcal S=\{(\xi_r,\eta_r)\}_{r=1}^m$;
         initialized $A,b,m_A$;
         $0<\alpha\leq1$, $\omega_i\geq0$, $0<\kappa<1$;
         iteration counts $N_{\mathrm{alt}},N_u$.
\State Initialize a $\tanh$ MLP $\mathrm{NN}_\phi$;
       include $b$ in $\phi$ and fix $A,m_A$.
\State Project all MLP weight matrices using
       Algorithm~\ref{alg:spectral-projection}.
\State Define $g_\phi(x)=\kappa m_A\mathrm{NN}_\phi(x)$,
       $u_\phi(x)=(Ax+b+g_\phi(x)-x)/\alpha$.
\For{$a=1,\ldots,N_{\mathrm{alt}}$}
    \State $C_{ij}\leftarrow(1-\alpha)\|x_i-y_j\|^2
           +\alpha\|x_i+u_\phi(x_i)-y_j\|^2$
    \State $\displaystyle
           \pi\leftarrow
           \arg\min_{\substack{P\geq0\\
           \sum_jP_{ij}=1/n_0\\
           \sum_iP_{ij}=1/n_1}}
           \sum_{i,j}P_{ij}C_{ij}$
    \For{$s=1,\ldots,N_u$}
        \State $\displaystyle
        \mathcal L_u\leftarrow
        \alpha\sum_{i,j}\pi_{ij}
        \|x_i+u_\phi(x_i)-y_j\|^2
        +\sum_{r=1}^m\omega_r
        \|u_\phi(\xi_r)-(\eta_r-\xi_r)\|^2$
        \State $\phi\leftarrow
               \operatorname{Adam}(\phi,\nabla_\phi\mathcal L_u)$
        \State Project all MLP weight matrices using
               Algorithm~\ref{alg:spectral-projection}.
    \EndFor
\EndFor
\State Recompute $C,\pi$ using the final $u_\phi$.
\State \Return $\pi,A,b,g_\phi,m_A,\kappa$.
\end{algorithmic}
\end{algorithm}

\begin{algorithm}[t]
\caption{Pullback flow matching}
\label{alg:pullback-fm}
\begin{algorithmic}[1]
\Require Datasets $X=\{x_i\}_{i=1}^{n_0}$,
         $Y=\{y_j\}_{j=1}^{n_1}$;
         matching matrix $\pi\geq0$ with $\sum_{i,j}\pi_{ij}=1$;
         deformation $A,b,g_\phi,m_A,\kappa$;
         velocity net $v_\theta$; batch size $B_{FM}$;
         training iterations $N_{\mathrm{FM}}$;
         tolerance $\epsilon>0$.
\State Freeze $A,b,g_\phi$.
\For{$n=1,\ldots,N_{\mathrm{FM}}$}
    \State $\mathcal L\leftarrow0$
    \For{$\ell=1,\ldots,B_{FM}$}
        \State Sample $(i,j)$ with probability $\pi_{ij}$;
               $t\sim\mathcal U[0,1]$.
        \State $z_0\leftarrow Ax_i+b+g_\phi(x_i)$,
               $z_t\leftarrow(1-t)z_0+ty_j$
        \State $x_t\leftarrow$ Algorithm~\ref{alg:fixed-point}
               $(t,z_t,A,b,g_\phi,m_A,\kappa,\epsilon)$
        \State $v\leftarrow v_\theta(t,x_t)$,
               $B_t\leftarrow tI+(1-t)A$
        \State $q\leftarrow B_tv+(1-t)Dg_\phi(x_t)v$
               \Comment{Evaluate by JVP.}
        \State $h\leftarrow y_j-z_0+Ax_t+b+g_\phi(x_t)-x_t$
        \State $\mathcal L\leftarrow\mathcal L+\|q-h\|^2/B_{FM}$
    \EndFor
    \State $\theta\leftarrow
           \operatorname{Adam}(\theta,\nabla_\theta\mathcal L)$
\EndFor
\State \Return $v_\theta$.
\end{algorithmic}
\end{algorithm}

\begin{algorithm}[t]
\caption{Fixed-point iteration for $x_t$}
\label{alg:fixed-point}
\begin{algorithmic}[1]
\Require $t\in[0,1]$, $z_t$;
         deformation $A,b,g_\phi,m_A,\kappa$;
         tolerance $\epsilon>0$.
\State $B_t\leftarrow tI+(1-t)A$;
       cache the LU factorization of $B_t$.
\State $x\leftarrow B_t^{-1}(z_t-(1-t)b)$
\State $\tau\leftarrow m_A(1-\kappa(1-t))\epsilon$
\While{$\|B_tx+(1-t)(b+g_\phi(x))-z_t\|>\tau$}
    \State $x\leftarrow B_t^{-1}
           (z_t-(1-t)(b+g_\phi(x)))$
\EndWhile
\State \Return $x_t\leftarrow x$.
\end{algorithmic}
\end{algorithm}

\begin{algorithm}[t]
\caption{Spectral norm projection}
\label{alg:spectral-projection}
\begin{algorithmic}[1]
\Require Weight matrix $W\in\mathbb R^{p\times q}$.
\State $r\leftarrow\min(p,q)$.
\State Compute the thin SVD:
       $W=U\operatorname{diag}(\sigma_1,\ldots,\sigma_r)V^{\mathsf T}$.
\State $\widetilde\sigma_i\leftarrow\min\{\sigma_i,1\}$,
       $i=1,\ldots,r$.
\State \Return $U\operatorname{diag}
       (\widetilde\sigma_1,\ldots,\widetilde\sigma_r)V^{\mathsf T}$.
\end{algorithmic}
\end{algorithm}


\end{document}